\documentclass[10pt,twocolumn,letterpaper]{article}
\usepackage[pagenumbers]{cvpr}
\usepackage[T1]{fontenc}
\usepackage[utf8]{inputenc}
\usepackage{microtype}
\usepackage{array}
\usepackage{multirow}
\usepackage{enumitem}
\usepackage{amsmath}
\definecolor{cvprblue}{rgb}{0.21,0.49,0.74}
\definecolor{GuiPrompt}{HTML}{356DA5}
\definecolor{TextPrompt}{HTML}{237B65}
\definecolor{TemplatePrompt}{HTML}{7051A1}
\definecolor{ExamplePrompt}{HTML}{A66B27}
\newcommand{\promptbox}[3]{%
  \par\medskip\noindent
  \begingroup
  \setlength{\fboxsep}{8pt}\setlength{\fboxrule}{0.6pt}%
  \fcolorbox{#1}{#1!6!white}{%
    \begin{minipage}{\dimexpr\linewidth-2\fboxsep-2\fboxrule\relax}
      \raggedright
      {\color{#1}\rmfamily\bfseries\small #2\par}
      \vspace{5pt}
      \ttfamily\fontsize{8.5}{11}\selectfont
      \setlength{\parindent}{0pt}\setlength{\parskip}{0pt}%
      #3
    \end{minipage}%
  }%
  \endgroup\par\medskip
}
\usepackage[breaklinks,colorlinks,allcolors=cvprblue]{hyperref}
\newcommand{\bench}{ScreenPlay}
\newcommand{\gem}{Gemini 3.7 Flash}
\newcommand{\glm}{GLM-5.3-Flash}
\newcommand{\kimi}{Kimi K3}
\newcommand{\deepseek}{DeepSeek V4.1 Flash}
\newcommand{\gpt}{GPT-6 Sol}

\def\confName{CVPR}
\def\confYear{2027}
\title{Beyond Getting It Done: Decoupling What Agents Achieve from How They See and Act}
\author{%
Luyang Si\textsuperscript{1,2}, Dongsheng Ma\textsuperscript{2,3}, Zhicheng Li\textsuperscript{4}, Zhixiong Han\textsuperscript{2}, Leyi Pan\textsuperscript{1}, Lijie Wen\textsuperscript{1}\\
{\normalsize \textsuperscript{1}Tsinghua University \quad \textsuperscript{2}Meituan \quad \textsuperscript{3}Peking University \quad \textsuperscript{4}Sichuan University}\\
{\small\href{mailto:sily23@mails.tsinghua.edu.cn}{\texttt{sily23@mails.tsinghua.edu.cn}}}%
}
\begin{document}
\maketitle
\begin{abstract}
Task completion and visually grounded interface control are related but distinct objectives for computer-use agents. When an agent fails a computer task, the outcome alone does not reveal whether the difficulty lies in solving the task or interacting with its interface. We introduce \bench{}, a benchmark of 90 tasks from six native open-source game projects, with screenshot observations, keyboard-and-mouse control, and native outcome verification. Every task has a matched text interface providing natural-language states and bounded symbolic actions while retaining the initial scenario, native rules, and goal. We evaluate five models and one human participant through both interfaces. The participant leads all models in GUI execution at 76.7\% (versus 68.9\% for the strongest model), whereas three models surpass the participant's 81.1\% score in text, pointing to visual interface control rather than underlying task reasoning as the primary agent bottleneck. Changing the interface also changes the leading model even though every model improves in aggregate: \gpt{} leads model GUI execution, yet its improved text score of 73.3\% ranks last; \kimi{} and \deepseek{} jointly lead in text at 87.8\%. These aggregate gains conceal opposing task-level effects: every model improves on Net, whereas four of five decline on Fifteen, and the participant and \gpt{} gain the same 4.4 percentage points through different task-level reversals. The interface therefore shapes both the challenge agents face and the strengths the benchmark rewards.
\end{abstract}

\section{Introduction}
Completing a computer task does not necessarily demonstrate the ability to operate its visual interface. A script can produce a requested spreadsheet without reading its layout or manipulating its controls. For computer-use agents, evaluating whether the work gets done therefore answers a different question from evaluating whether the agent can accomplish it by seeing and acting through an interface.

Existing benchmarks largely fall into two categories: end-to-end workflow evaluations and component grounding evaluations. End-to-end benchmarks such as OSWorld~\cite{osworld} and OSWorld~2.0~\cite{osworld2} evaluate practical workflows that can combine graphical interaction with command-line or programmatic solutions; WeaveBench~\cite{weavebench} studies interleaved GUI and CLI/code orchestration, ComputerRL~\cite{computerrl} combines programmatic APIs with GUI actions, and structured observations or semantic element references can supply information otherwise recovered from rendered interfaces~\cite{playwright_aria,playwright_locators}. While these settings measure end-to-end task completion, the interplay of multiple interaction channels introduces confounding factors when attributing performance to visual control. Conversely, grounding benchmarks such as ScreenSpot-Pro~\cite{screenspotpro} and UI-Vision~\cite{uivision} isolate visual perception through target localization, layout grounding, and single-step action prediction. However, evaluating isolated perceptual skills is too narrow to test whether an agent can choose a sequence of actions, track state changes, and respond to visual feedback until a goal is reached. Bridging these two paradigms requires an evaluation that measures verified end-to-end task completion while isolating and decoupling the interaction channel.

While OSUniverse~\cite{osuniverse} evaluates screenshot-only desktop interaction and Cradle~\cite{cradle} and SIMA~\cite{sima} explore visual control in games and virtual environments, separating interface execution from underlying task competence requires comparing matched channels on the same tasks. We introduce \bench{} to achieve this across 90 tasks from six native open-source game projects. Native games serve as an effective vehicle for two reasons: first, their self-contained visual loops require agents to observe game-window screenshots and act strictly through bounded keyboard-and-mouse controls---with no terminal, coding scripts, or semantic APIs to bypass the GUI; second, we deliberately select games with structured states and rules that can be faithfully textualized to supply a matched second channel. Moving a card legally, operating a transport route, or completing a construction objective requires actions whose consequences persist beyond a single click, while private native engine state supports reproducible initialization and outcome verification.

\begin{figure*}[t]
\centering
\includegraphics[width=0.90\textwidth]{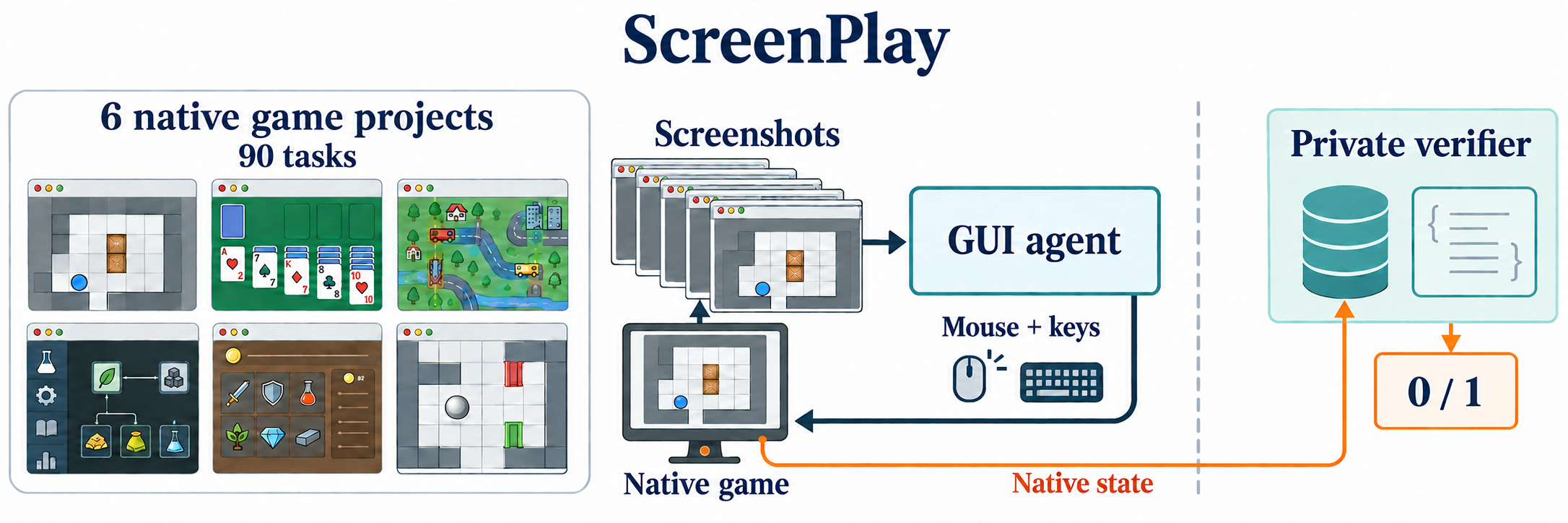}
\caption{\textbf{What GUI completion measures: visual interaction with native-verified outcomes.} \bench{} contains 90 tasks from six native game projects. Screenshots and low-level inputs connect the agent to the environment; private native state verifies completion. Our text abstraction changes the observation--action path while retaining task rules and goals (Sec.~\ref{sec:ablation}). Game vignettes are conceptual illustrations; recorded interfaces appear in Appendix~\ref{app:interfaces}.}
\label{fig:overview}
\end{figure*}

To examine how performance changes when states and operations are made explicit, we pair every GUI task with a text interface. Across all 90 tasks, the paired conditions preserve the initial scenarios, native rules, and success criteria while replacing screenshots and GUI inputs with natural-language states and bounded symbolic actions. This full-suite comparison reveals which failures disappear, which persist, and which successes are lost across interfaces.

We evaluate five models and one human participant on all 90 tasks through both interfaces. In the GUI condition, the human participant leads all models (76.7\% versus 68.9\% for the strongest model), whereas in text, three models surpass the participant's 81.1\% score (reaching 87.8\%), indicating that current computer-use agents are bottlenecked more by visual interface operation than by task reasoning. Across models, all improve in aggregate under text abstraction, but the ranking changes: \gpt{} leads model GUI execution and ranks last in text (73.3\%), while \kimi{} and \deepseek{} jointly lead in text (87.8\%). The gains also vary by task: every model improves on Net, whereas four of five decline on Fifteen. By changing which information and operations are supplied directly, interface design shapes both the work agents must perform and the abilities a benchmark rewards.

Our contributions are:
\begin{enumerate}[leftmargin=*,itemsep=1pt,topsep=3pt]
\item A benchmark of 90 native-game tasks in which agents observe screenshots and act through low-level keyboard-and-mouse inputs, with reproducible scenarios and native verification of outcomes and constraints.
\item Task-matched text interfaces for all 90 tasks, enabling direct comparisons between screenshot-based control and symbolic execution under shared native rules.
\item A five-model analysis of interface gaps and changes in model ordering, including task-level reversals, full-suite text results, and a human baseline across both interfaces.
\end{enumerate}

\section{Related Work}
\paragraph{End-to-end computer tasks and multi-channel hybrids.}
Task-oriented benchmarks such as OSWorld~\cite{osworld} and OSWorld~2.0~\cite{osworld2} evaluate application workflows that combine GUI interaction with CLI scripting and accessibility-tree observations. End-to-end agent frameworks similarly leverage hybrid channels: UI-TARS~\cite{uitars} learns screenshot-based reasoning and action while UI-TARS-2~\cite{uitars2} adds multi-turn reinforcement learning in a hybrid environment; ComputerRL~\cite{computerrl} trains agents with combined APIs and GUI actions; OpenCUA~\cite{opencua} provides demonstration infrastructure; and WeaveBench~\cite{weavebench} requires interleaved GUI and CLI/code operations within a single workflow. While these settings capture practical automation, channel interleaving confounds the evaluation of pure visual control, and screenshot-only desktop suites such as OSUniverse~\cite{osuniverse} lack a paired non-visual baseline to isolate reasoning failures. \bench{} complements these works by comparing outcomes across separate, task-matched GUI and text conditions.

\paragraph{GUI perception, grounding, and visual search.}
UI-Vision~\cite{uivision} evaluates element grounding, layout grounding, and action prediction, while ScreenSpot-Pro~\cite{screenspotpro} benchmarks high-resolution localization and introduces ScreenSeekeR for cascaded visual search. Several methods improve localization through region selection, cropping, or zooming: GUI-Lens~\cite{guilens} uses OCR/component references and crop verification, AutoFocus~\cite{autofocus} guides region selection and zoom through coordinate uncertainty, and RegionFocus~\cite{regionfocus} crops and magnifies regions while using visual landmarks for action candidates and interaction history. To connect localization with execution, GUI-Actor~\cite{guiactor} combines an attention-based action head with candidate verification. \bench{} connects these local component skills to full task sequences requiring state tracking, manipulation, and completion recognition.

\paragraph{Paired diagnostics and interface abstraction.}
ROSE~\cite{rose} compares counting and coordinate-action outputs from matched scenes, diagnosing consistency across output requirements and region constraints. ScratchWorld~\cite{scratchworld} is a close task-level counterpart: its primitive mode supplies screenshots and indexed elements for GUI block editing, while its composite mode supplies pseudocode states and semantic APIs, changing both observations and actions. MAS-Bench~\cite{masbench} augments mobile GUI control with APIs, deep links, and reusable scripts to evaluate shortcut use and generation. \bench{} instead pairs screenshot-only control with explicit text states and symbolic actions across native games with spatial, sequential, resource, and control demands, emphasizing model ranking changes, opposing task-family effects, and different success sets hidden by aggregate gains.

\paragraph{Game environments and executable verification.}
BALROG~\cite{balrog}, Orak~\cite{orak}, and VideoGameBench~\cite{videogamebench} evaluate agents across game environments, including visual gameplay and inference-time pausing. Browser-based GameWorld~\cite{gameworld} combines screenshots with low-level or semantic controls and verifiable goals, while Cradle~\cite{cradle} and SIMA~\cite{sima} establish visual keyboard-and-mouse control in native games and virtual worlds. To ensure reliable evaluation, SWE-bench~\cite{swebench} validates repository-level tasks through execution, and ENVS~\cite{envs} searches live environments for verified action sequences to construct training supervision. \bench{} uses private native engine state to initialize tasks, validate reference trajectories, and score paired GUI/text outcomes across five models. Appendix~\ref{app:related} compares environments, interfaces, and evaluation targets.

\section{Benchmark Construction}
\label{sec:benchmark}
\subsection{Projects and task distribution}
\bench{} uses six independently maintained open-source projects. Every project contributes 15 tasks, with five tasks at each difficulty level: easy, medium, and hard. The suite has 90 unique task IDs. Tatham's Fifteen, Net, and Untangle form three puzzle families within one project.

The projects are selected for complementary combinations of atomic capabilities (Table~\ref{tab:mechanisms}). All tasks require visual object grounding. Their additional demands include spatial reasoning, dependency tracking, allocation, delayed-outcome verification, revealed-state memory, and continuous control. These capabilities overlap within a task; Fig.~\ref{fig:capabilities} summarizes task coverage from the mechanism annotations.

\begin{table*}[t]
\caption{\textbf{Atomic demands and their composition.} Each project contributes 15 tasks. The listed capabilities describe demands present within a project; individual tasks combine different subsets.}
\label{tab:mechanisms}
\centering\small
\begin{tabular}{@{}p{0.17\textwidth}p{0.32\textwidth}p{0.43\textwidth}@{}}
\toprule Project & Atomic capabilities & Combined constraints \\
\midrule
OpenTTD~\cite{software_openttd} & Topology; sequencing; event tracking & Repairs, route orders, actual visits, cash preservation, and depot return \\
Singularity~\cite{software_singularity} & Dependency reasoning; allocation; progress monitoring & Research prerequisites, computing capacity, construction, upkeep, and safety \\
Endless Sky~\cite{software_endless_sky} & Quantity reading; arithmetic; selective transactions & Cargo capacity, cash, crew, exact inventory, and retained equipment \\
FreeCell~\cite{software_pysolfc} & Card identification; order reasoning; temporary storage & Alternating-color sequences, free cells, empty columns, and foundation prerequisites \\
Enigma~\cite{software_enigma} & Force control; navigation; revealed-state memory & Inertia, terrain, hazards, keys/gates, remembered pairs, and survival \\
Tatham~\cite{software_tatham} & Ordering; local/global connectivity; crossing geometry & Gap routing and settled tiles; barriers and wrapping; legal planar layouts \\
\bottomrule
\end{tabular}
\end{table*}

\subsection{Task instances and objectives}
A task is defined by
\begin{equation}
\tau=(R,v,x_0,g,\mathcal{C},B,\mathcal{V}),
\end{equation}
where $R$ is the game repository, $v$ its fixed version, $x_0$ the initial scenario, $g$ the public goal, $\mathcal{C}$ the declared constraints, $B$ the interaction and simulation budgets, and $\mathcal{V}$ the evaluator. Initial scenarios are stored as game-specific saves, layouts, or level assets and are restored for each attempt. The interface exposes the goal and rules, while scenario parameters and private state are retained by the trusted harness.

Goals admit multiple strategies while specifying concrete terminal and process conditions. Transport tasks check actual visits and depot return; trading tasks check cargo, cash, equipment, and borrowing. Task assets, viewport geometry, coordinate mapping, and simulation policy are fixed before evaluation. Public descriptions provide goals, rules, and input conventions.

\subsection{Difficulty design and task validation}
Difficulty increases through the composition of task mechanisms and constraints. Easy tasks isolate a core operation; medium tasks coordinate multiple operations or states; hard tasks add longer dependencies, tighter resource constraints, information tracking, or more demanding physical control. This progression is instantiated within each project, from direct moves or single-object goals to multi-stage objectives with interacting constraints.

All 90 tasks have at least one successful authored desktop trace. The selected traces contain 3,000 decisions and 3,090 screenshots: the initial observation plus one observation per decision. Trace lengths range from 1 to 240, with median 20. These successful trajectories provide a task-level reference for analyzing decision efficiency.

\subsection{Native-state verification}
The evaluator uses native completion predicates and task-specific state or event checks. If $x_t$ is the private game state and $H_{0:t}$ its event history, the binary objective is
\begin{equation}
y_\tau = \mathbb{1}\!\left[G_\tau(x_t)\land C_\tau(H_{0:t},x_t)\right].
\end{equation}
$G_\tau$ represents the terminal goal, while $C_\tau$ includes required trajectory-wide and terminal constraints. Validity checks enforce solver restrictions and puzzle identity. Enigma scores marble death as failure. Cargo goals must retain required equipment; transport evaluation distinguishes explicit user orders from engine-generated implicit records and checks actual visits separately.

An explicit \texttt{finish} triggers evaluation of the current state. The harness also evaluates after each input and terminates on valid success. Validation covers unsolved initial states, idle simulation behavior, reference completions, and negative cases.

\section{Visual-Control and Evaluation Protocol}
\label{sec:protocol}
The GUI condition evaluates visual understanding and interface operation through a common screenshot-and-input loop. The text condition in Sec.~\ref{sec:ablation} uses the same task goals and native game rules.

\subsection{Observation and action interface}
At decision $t$, the agent receives a native-window screenshot $I_t$, the public task specification, remaining budgets, and an execution receipt:
\begin{equation}
o_t=\left(g,\mathcal{C},B_t,I_{\max(0,t-k+1):t},T_{0:t}\right).
\end{equation}
$T_{0:t}$ contains textual interaction history; $k=5$ retains the current image and up to four earlier screenshots. The action vocabulary is \texttt{click}, \texttt{mouse\_move}, \texttt{drag}, \texttt{key\_press}, \texttt{wait}, and \texttt{finish}. Coordinates refer to the supplied image. The executor validates one action per decision and applies it through PyAutoGUI. Invalid actions consume a decision. Observation and action identifiers prevent duplicate execution.

\paragraph{Agent observations and evaluator access.}
\bench{} separates the information available for acting from the information used for verification. In the GUI condition, agents observe rendered game windows and issue bounded keyboard-and-mouse inputs, with no terminal, arbitrary code execution, or semantic game APIs exposed. The harness separately accesses private native state to restore task instances, advance the simulation, and check terminal goals and trajectory constraints. This separation makes visual interaction necessary for the agent while allowing task outcomes to be checked against native state and event records, as opposed to the agent's own success claims.

\subsection{Shared evaluation budgets}
Simulation is frozen during inference and advances after an action by up to six update opportunities, or eight in OpenTTD. Wait duration determines its advancement allowance; game pause and modal state remain part of the interaction.

GUI and text conditions use identical evaluation budgets: 100 decisions per task, an 8,192-token output allowance per model request, a 600-second request timeout, and a 3,600-second episode deadline. The evaluator scores the state reached within this common budget; later success receives no credit. Both conditions use the same decision accounting, timeout handling, and termination rules. A 3,900-second worker limit protects the runner. Native simulation constraints remain active.

\subsection{Termination and scoring}
The evaluator checks goal completion after each action and terminates on success. A model action that minimizes or closes its game window is counted as failure. External service or desktop faults can be recovered without awarding a task outcome; native losses, task violations, and exhausted evaluation budgets receive zero. An explicit \texttt{finish} evaluates the current state.

Each project contributes 15 tasks, so equal weighting across the six projects gives the same overall score as the unweighted success rate over all 90 tasks. The paired GUI/text comparison uses this same 90-task suite.

\section{Decoupling through Text-Only Abstraction}
\label{sec:ablation}
\subsection{What the intervention measures}
For a task $\tau$ in the 90-task paired suite, let $y^{G}_{\tau}$ and $y^{T}_{\tau}$ denote verified success under the GUI and text conditions. On a paired task set $\mathcal{P}$, we report
\begin{equation}
\Delta_{\mathcal{P}}=\frac{1}{|\mathcal{P}|}\sum_{\tau\in\mathcal{P}}(y^{T}_{\tau}-y^{G}_{\tau}),
\end{equation}
alongside the four joint outcomes: success in both conditions, text only, GUI only, and neither. Because both conditions share the initial scenario, core game rules, and native verifier, $\Delta_{\mathcal{P}}$ and the joint outcomes isolate how state representation and action abstraction interact with task reasoning---distinguishing capabilities expressed across both channels, those unlocked or lost under a single interface, and tasks that remain unsolved in either condition.

\subsection{Natural-language state and bounded actions}
Each text interface expresses the current state through explicit objects, relations, and available controls. The agent receives the task goal, rules, and an action schema, emits one structured tool call, and observes the result of its native execution.

\begin{table*}[t]
\caption{\textbf{GUI--text interface differences by task family.} Initial states, goals, and native rules are shared. Observation precision, feedback, action granularity, and execution mechanics can change the effective difficulty.}
\label{tab:abstraction}
\centering\small
\begin{tabular}{@{}p{0.12\textwidth}p{0.25\textwidth}p{0.25\textwidth}p{0.30\textwidth}@{}}
\toprule Family & GUI interface & Text interface & Remaining asymmetries \\
\midrule
Fifteen & Read tile positions; select a pixel cell & Explicit rows; \texttt{slide(row,column)} & Exact cell identity and smaller action vocabulary; native multi-tile slides retained \\
Net & Interpret wire ends and colors; rotate/lock tiles & Explicit wires, barriers and IDs; rotate/lock & Exact topology supplied; powered-color feedback and some GUI conveniences omitted \\
Untangle & Infer edges and node identity; select and drag & Labeled nodes and exact edges; move a node & Graph transcription supplied; destination geometry and native overlap picking remain \\
FreeCell & Read ranks/suits; select sequences and drag & Ordered stacks; symbolic suffix transfer & Removes hit-testing, selection and animation; native storage/capacity rules retained \\
Endless Sky & Navigate panels; read values; click or double-click & Current-panel quantities; one-unit operations & Panel switching simplified; transaction granularity and available shortcuts differ \\
OpenTTD & Read map and panels; edit roads and orders & Movable tile viewport; panel controls, station selection, aligned road segments & Local view and panel state; routing decisions, native timing and outcome checks \\
Singularity & Read dialogs; select controls and sliders & Visible dialog text and controls; row/button selection, slider and text-field edits & Separate scroll, selection and confirmation; prerequisites, allocation and construction timing \\
Enigma & Read board; control marble with mouse input & Visible board and marble coordinates; bounded relative mouse impulses & Force over destination control; inertia, collisions, terrain, inventory and hidden relations \\
\bottomrule
\end{tabular}
\end{table*}

Across families, the adapters make object identities, relations, and available controls explicit while retaining native state transitions (Table~\ref{tab:abstraction}). Actions remain task-specific: selecting a card sequence, editing a vehicle order, adjusting a dialog control, or applying a mouse impulse. In Enigma, an impulse specifies force without setting a destination, so inertia and collisions remain part of control. Text changes state and action representation without replacing native execution with a solver.

\subsection{Alignment and validation}
The text condition follows the same step limits, request timeouts, and episode budgets as GUI evaluation (Sec.~\ref{sec:protocol}). Both conditions retain the five most recent state observations, including the current one. Older board descriptions are removed just as older screenshots are removed; other instructions, model text, actions, and receipts remain. Invalid actions, no-ops, undo, redo, waits, and termination requests consume decisions. Restart, where permitted, does not reset the budget; FreeCell has no restart tool. The same decision accounting applies to productive actions, rejected proposals, and recovery operations.

Validation combines native reference execution with interface and boundary checks across all six projects. Fifteen, Net, Untangle, FreeCell, and Endless Sky are checked against their reference execution or goals. OpenTTD, Singularity, and Enigma are checked for initialization, observations and actions, frozen simulation, forbidden operations, and zero-duration waits, with authored trajectories validating feasible native solutions. Appendices~\ref{app:text} and~\ref{app:text90} specify coverage; complete text efficiency references cover the 45 puzzle, card, and port tasks.

\section{Experiments}
\label{sec:experiments}
\subsection{Models and evaluation sets}
We evaluate \gem{}~\cite{model_gemini37}, \glm{}~\cite{model_glm53}, \kimi{}~\cite{model_kimi3}, \deepseek{}~\cite{model_deepseek41}, and \gpt{}~\cite{model_gpt6sol} on the same 90 GUI and text tasks, yielding 450 model--task pairs. Both conditions follow the unified protocol in Sec.~\ref{sec:protocol}. The tables also include one human participant evaluated on the same 90 tasks through both interfaces (Appendix~\ref{app:human}).

\subsection{Completion through the native visual interface}
The human participant achieves the highest overall GUI score, while model rankings vary across projects. Across the full 90-task suite, the human participant completes 69 tasks (76.7\%), compared with 62 (68.9\%) for GPT, 55 (61.1\%) for Kimi, 53 (58.9\%) for DeepSeek, 43 (47.8\%) for Gemini, and 42 (46.7\%) for GLM. Table~\ref{tab:fullgui} reports the project breakdown. Among models, GPT is strongest on OpenTTD (12/15) and achieves perfect scores on FreeCell and Endless Sky (15/15 each), but completes only 3/15 Enigma tasks, trailing Gemini, Kimi, and DeepSeek (5/15 each). Full task and difficulty breakdowns appear in the appendix.

\begin{table}[t]
\caption{\textbf{Full-suite GUI results.} Successes out of 15 tasks per project. Human: one participant. All entries use the shared evaluation budgets in Sec.~\ref{sec:protocol}.}
\label{tab:fullgui}
\centering\small
\setlength{\tabcolsep}{2pt}
\begin{tabular}{@{}lrrrrrr@{}}
\toprule
Project & Gemini & GLM & Kimi & DeepSeek & GPT & Human \\
\midrule
OpenTTD & 7 & 3 & 5 & 5 & 12 & 9 \\
Singularity & 6 & 8 & 11 & 9 & 9 & 8 \\
Endless Sky & 10 & 14 & 15 & 13 & 15 & 15 \\
FreeCell & 6 & 10 & 14 & 15 & 15 & 15 \\
Enigma & 5 & 2 & 5 & 5 & 3 & 9 \\
Tatham & 9 & 5 & 5 & 6 & 8 & 13 \\
\midrule
Total & 43/90 & 42/90 & 55/90 & 53/90 & 62/90 & 69/90 \\
Rate (\%) & 47.8 & 46.7 & 61.1 & 58.9 & 68.9 & 76.7 \\
\bottomrule\end{tabular}

\end{table}

\subsection{Overall gains change the leading model}
\label{sec:textresults}
Every model improves under text abstraction, but the leading model changes. Table~\ref{tab:paired} compares both interfaces on all 90 tasks. GPT leads model GUI execution at 62/90 (68.9\%) yet finishes last in text at 66/90 (73.3\%), whereas Kimi and DeepSeek surge from 55/90 and 53/90 in GUI to jointly lead in text at 79/90 (87.8\%). Across all 450 model--task pairs, 129 succeed only in text and 14 succeed only in GUI, with every model recording at least one GUI-only success.

\begin{table}[t]
\caption{\textbf{Paired GUI--text outcomes on 90 tasks.} $\Delta$ is Text minus GUI (pp). Joint columns partition each agent's tasks. ``Text only''/``GUI only'' mean success exclusively through that interface. Human is one participant.}
\label{tab:paired}
\centering\small
\setlength{\tabcolsep}{1pt}
\begin{tabular}{@{}lrrrrrrr@{}}
\toprule
Agent & GUI & Text & $\Delta$ (pp) & Both & Text only & GUI only & Neither \\
\midrule
Gemini & 43/90 & 69/90 & +28.9 & 40 & 29 & 3 & 18 \\
GLM & 42/90 & 77/90 & +38.9 & 41 & 36 & 1 & 12 \\
Kimi & 55/90 & 79/90 & +26.7 & 53 & 26 & 2 & 9 \\
DeepSeek & 53/90 & 79/90 & +28.9 & 52 & 27 & 1 & 10 \\
GPT & 62/90 & 66/90 & +4.4 & 55 & 11 & 7 & 17 \\
\midrule
Human & 69/90 & 73/90 & +4.4 & 65 & 8 & 4 & 13 \\
\bottomrule\end{tabular}

\end{table}

\subsection{Interface gains differ across task families}
\begin{figure*}[t]
\centering
\includegraphics[width=\textwidth]{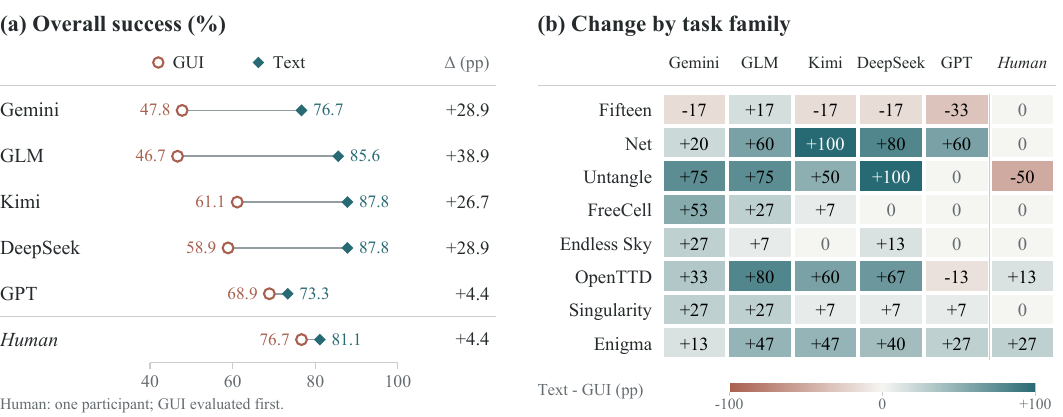}
\caption{\textbf{Interface dependence varies across models and game families.} (a) Success rates on 90 tasks for five models and one human participant. (b) Text minus GUI success by family (rounded pp). Family sizes: Fifteen 6, Net 5, Untangle 4; others 15 each.}
\label{fig:results}
\end{figure*}

Net provides the most consistent gain: Gemini improves from 4/5 to 5/5, GLM from 0/5 to 3/5, Kimi from 0/5 to 5/5, DeepSeek from 1/5 to 5/5, and GPT from 1/5 to 4/5. Exact wire directions, barriers, and tile identities make the connectivity problem explicit. Untangle also improves for Gemini, GLM, Kimi, and DeepSeek; GPT remains at 3/4 in both conditions. These patterns are consistent with substantial demands from constructing and manipulating spatial relations through the GUI.

The gap in card and port operations narrows for the stronger GUI runs. Gemini's FreeCell score rises from 6/15 to 14/15, GLM's from 10/15 to 14/15, and Kimi's from 14/15 to 15/15. DeepSeek and GPT already solve all 15 GUI tasks and retain that score in text. In Endless Sky, Kimi and GPT likewise score 15/15 under both interfaces. Enigma improves for every model.

OpenTTD improves for four models, while GPT falls from 12/15 to 10/15. This family-level decline contains gains and losses on individual tasks, as the next subsection details.

Fifteen reverses the general direction of improvement. Gemini and Kimi each fall from 4/6 to 3/6, DeepSeek from 5/6 to 4/6, and GPT from 4/6 to 2/6; only GLM improves, from 4/6 to 5/6. The contrast is sharpest in Fifteen-12: GPT succeeds in 12 GUI decisions but exhausts all 100 permitted decisions when given explicit text states. Making the board configuration explicit is therefore insufficient to recover even a solution that the model reaches through the visual interface. Together with the consistent gains on Net, this result shows why text abstraction must be evaluated task by task: it can unlock successful behavior in one setting while failing to preserve it in another. Figure~\ref{fig:results} shows this family-specific pattern.

\subsection{A small net gain hides 18 changed outcomes}
Across the suite, 18 of GPT's 90 tasks (20.0\%) change outcome despite a net gain of four. Its 11 text-only successes span Net (3), Enigma (4), OpenTTD (3), and Singularity (1), while its seven GUI-only successes occur in OpenTTD (5) and Fifteen (2). All 30 card and port tasks succeed through both interfaces.

OpenTTD provides the clearest example of opposing effects within one family. GPT solves 12/15 tasks through GUI and 10/15 through text, but this net loss of two conceals eight changed outcomes: three text-only and five GUI-only successes. The traces show contrasting patterns of task progression. In \emph{road-gap-2}, GPT repairs both marked gaps with one symbolic road action at decision 4, starts the bus at decision 7, and succeeds at decision 14. Through the GUI, it repairs the gaps by decision 35 but starts the bus only at decision 96, leaving the East Stop unvisited at the 100-decision cutoff. The opposite pattern appears in \emph{central-extension}: the text agent adds Central Stop by decision 6, but spends 97 of its first 100 decisions opening panels or moving the viewport without starting the bus; the GUI run succeeds in 42 decisions. These cases distinguish successful local operations from timely progression toward the task goal.

The Fifteen losses include Fifteen-12, discussed above, and Fifteen $4\!\times\!3$, which succeeds in 49 GUI decisions but reaches a text request timeout after 43 decisions. The 17 joint failures span Fifteen, Net, Untangle, Singularity, and Enigma.

\begin{figure*}[t]
\centering
\includegraphics[width=0.95\textwidth]{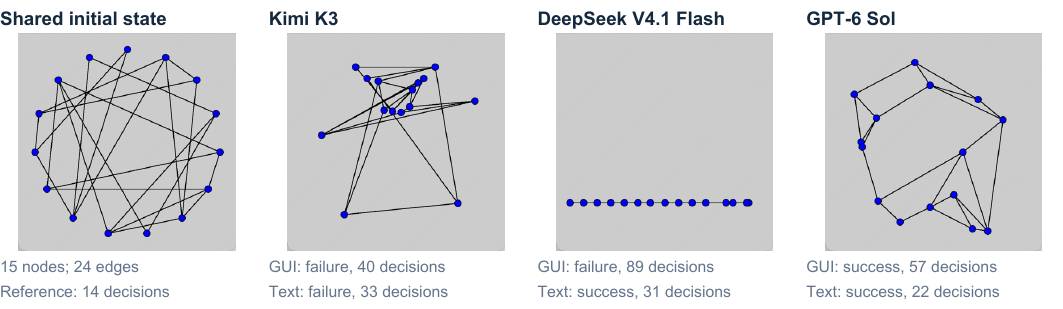}
\caption{\textbf{Untangle-15 from a shared initial state.} The three right panels show GUI terminal states. DeepSeek collapses all vertices onto a horizontal line, leaving the native goal unsatisfied. GPT reaches a valid embedding; Kimi retains intersecting edges. The bottom labels give each model's GUI and text outcome and decision count.}
\label{fig:case}
\end{figure*}

\subsection{Decision efficiency under both interfaces}
Let $D_G,D_T$ be decisions and $L_G,L_T$ the lengths of successful references through each interface. Reference-normalized GUI/text comparisons use the 45 puzzle, card, and port tasks with complete reference coverage. On tasks solved in both conditions, median normalized effort falls from 1.50 to 1.00 for Gemini, 1.15 to 1.00 for DeepSeek, and 1.04 to 1.00 for GPT; GLM and Kimi remain at 1.00 (Table~\ref{tab:textefficiency}).

Raw counts capture action granularity within the same jointly solved subsets. Kimi's median is 16 GUI versus 17 text decisions, and GPT's is 16 versus 18.5. GPT's Endless Sky manifest trace uses six double-clicks and succeeds in eight GUI decisions, compared with 13 single-operation text decisions. Reliability and interaction length therefore capture different aspects of execution.

Separately, across successful GUI tasks in the full 90-task suite, median $D_G/L_G$ values are 1.67, 1.43, 1.00, 1.24, and 1.14 for Gemini, GLM, Kimi, DeepSeek, and GPT. The human GUI median is 1.00. Table~\ref{tab:efficiency} reports this full-suite GUI analysis.

\subsection{Case study: three ways to approach Untangle-15}
\label{sec:case}
Untangle-15 asks the agent to reposition 15 vertices so that the native game accepts the layout as untangled. The instance contains 24 edges and has a successful 14-decision reference. Figure~\ref{fig:case} compares Kimi, DeepSeek, and GPT from the same initial state.

DeepSeek issues 71 drags across 89 GUI decisions, ending with all 15 vertices on one horizontal line. The resulting overlapping layout fails the native completion check. With explicit node identities and edge endpoints in text, the same model solves the task in 31 decisions. This contrast links its GUI failure to forming and maintaining a useful representation of the graph during manipulation.

GPT succeeds in both conditions: 57 GUI decisions, including 56 drags, versus 22 text decisions. Its valid GUI embedding takes roughly four times the reference length, exposing an efficiency gap even after task completion. Kimi uses 34 drags in 40 GUI decisions and finishes unsolved; its text attempt is also unfinished after 33 decisions. Together, the cases separate three outcomes: text-only success, successful execution with substantial extra interaction, and difficulty shared by both interfaces.

\subsection{Human performance}
\label{sec:extensionhuman}
One student uninvolved in task design scores 69/90 in GUI (76.7\%) and 73/90 in text (81.1\%), with Enigma improving from 9/15 to 13/15, OpenTTD rising from 9/15 to 11/15, and Untangle falling from 4/4 to 2/4 (Appendix~\ref{app:human}). Eight text-only and four GUI-only successes yield the same 4.4-point gain as GPT, but with 12 changed outcomes rather than 18; the four GUI-only tasks are disjoint from all model GUI-only sets, while three text-only tasks overlap GPT's. Overall, the participant leads all models in GUI (versus 68.9\% for GPT), whereas three models score higher in text, up to 87.8\%, underscoring that the primary bottleneck for current agents lies in operating the visual interface rather than solving the underlying tasks. Because the participant completed the GUI condition first, this comparison does not separate interface effects from possible benefits of prior task exposure.
\section{Discussion}
\label{sec:discussion}
\paragraph{The interface shapes the work required.}
An agent interface determines which parts of a problem arrive already resolved and which the model must work out through interaction. Supplying explicit graph connectivity in Net or Untangle moves the starting point of reasoning beyond visual reconstruction, whereas supplying an explicit sliding-tile board in Fifteen still leaves a sequence of moves to discover. Depending on the task, the adapters also change selection mechanics, available feedback, action granularity, and access to spatial context (Table~\ref{tab:abstraction}). Moreover, explicit state and symbolic actions can simplify local edits without ensuring that the agent proceeds to the next required operation, as the OpenTTD traces show by separating correct configuration changes from timely task completion. Interface design thus changes the work that remains for the agent, even when the game rules and goal stay fixed.

\paragraph{Aggregate gains hide different successes.}
\gpt{} changes outcome on one fifth of the suite despite gaining only four tasks overall, and its net loss in OpenTTD conceals shifts in both directions; likewise, the human participant gains the same four tasks overall as GPT, yet none of the participant's GUI-only successes overlap with GPT's GUI-only set. An interface with a higher aggregate score therefore need not preserve the successes achieved through another interface. Paired outcomes are necessary to capture not only the magnitude of a score change, but also which specific task capabilities persist across representations or depend on a given interaction channel.
\paragraph{Improving interfaces and execution.}
The coexistence of GUI-only and text-only successes motivates interfaces that expose useful task structure while retaining visual layout. One direct test is to add relational annotations to screenshots and compare the resulting outcomes with the GUI and text conditions. Model-side improvements address a complementary question: can better grounding~\cite{guilens,regionfocus,autofocus}, action verification~\cite{guiactor}, or trajectory supervision~\cite{envs} improve execution under a fixed interface? \bench{} can evaluate these changes through task completion and reference-normalized interaction effort, while trajectory inspection can identify whether fewer failed selections, corrective actions, or planning detours account for the improvement.

\section{Conclusion}
\bench{} evaluates visual control and text-based execution across 90 native-game tasks, alongside a human baseline. Its screenshot-based GUI condition and matched text interface share task rules, with native state supporting initialization and verification. Across five models, changing the interface alters the leading model and produces opposing effects across and within task families. Reference trajectories quantify the effort of successful execution.

\clearpage
\section*{LLM Usage Statement}
We used OpenAI Codex for language polishing and assistance with benchmark testing. The models evaluated as benchmark agents are listed in Section~\ref{sec:experiments}.

{\small
\bibliographystyle{ieeenat_fullname}
\bibliography{references}

@article{osworld,
  title={{OSWorld: Benchmarking Multimodal Agents for Open-Ended Tasks in Real Computer Environments}},
  author={Xie, Tianbao and Zhang, Danyang and Chen, Jixuan and others},
  journal={arXiv preprint arXiv:2404.07972},
  year={2024}
}

@article{osworld2,
  title={{OSWorld 2.0: Benchmarking Computer Use Agents on Long-Horizon Real-World Tasks}},
  author={Yuan, Mengqi and Zhou, Zilong and Xiong, Xinzhuang and others},
  journal={arXiv preprint arXiv:2606.29537},
  year={2026}
}

@article{gameworld,
  title={{GameWorld: Towards Standardized and Verifiable Evaluation of Multimodal Game Agents}},
  author={Ouyang, Mingyu and Hu, Siyuan and Lin, Kevin Qinghong and others},
  journal={arXiv preprint arXiv:2604.07429},
  year={2026}
}

@article{cradle,
  title={{Cradle: Empowering Foundation Agents Towards General Computer Control}},
  author={Tan, Weihao and Zhang, Wentao and Xu, Xinrun and others},
  journal={arXiv preprint arXiv:2403.03186},
  year={2024}
}

@article{videogamebench,
  title={{VideoGameBench: Can Vision-Language Models complete popular video games?}},
  author={Zhang, Alex L. and Griffiths, Thomas L. and Narasimhan, Karthik R. and others},
  journal={arXiv preprint arXiv:2505.18134},
  year={2025}
}

@article{orak,
  title={{Orak: A Foundational Benchmark for Training and Evaluating LLM Agents on Diverse Video Games}},
  author={Park, Dongmin and Kim, Minkyu and Choi, Beongjun and others},
  journal={arXiv preprint arXiv:2506.03610},
  year={2025}
}

@article{balrog,
  title={{BALROG: Benchmarking Agentic LLM and VLM Reasoning On Games}},
  author={Paglieri, Davide and Cupia{\l}, Bart{\l}omiej and Coward, Samuel and others},
  journal={arXiv preprint arXiv:2411.13543},
  year={2024}
}

@article{sima,
  title={{Scaling Instructable Agents Across Many Simulated Worlds}},
  author={{SIMA Team}},
  journal={arXiv preprint arXiv:2404.10179},
  year={2024}
}

@article{opencua,
  title={{OpenCUA: Open Foundations for Computer-Use Agents}},
  author={Wang, Xinyuan and Wang, Bowen and Lu, Dunjie and others},
  journal={arXiv preprint arXiv:2508.09123},
  year={2025}
}

@article{swebench,
  title={{SWE-bench: Can Language Models Resolve Real-World GitHub Issues?}},
  author={Jimenez, Carlos E. and Yang, John and Wettig, Alexander and others},
  journal={arXiv preprint arXiv:2310.06770},
  year={2023}
}

@misc{software_openttd,
  title={{OpenTTD}},
  author={{OpenTTD contributors}},
  year={2026},
  howpublished={Open-source software},
  note={Repository snapshot 14ec60f24854}
}

@misc{software_pysolfc,
  title={{PySolFC}},
  author={{PySolFC contributors}},
  year={2026},
  howpublished={Open-source software},
  note={Repository snapshot 734cdd3b4d39}
}

@misc{software_enigma,
  title={{Enigma}},
  author={{Enigma contributors}},
  year={2026},
  howpublished={Open-source software},
  note={Repository snapshot fa918466716e}
}

@misc{software_tatham,
  title={{Simon Tatham's Portable Puzzle Collection}},
  author={{Simon Tatham's Portable Puzzle Collection contributors}},
  year={2026},
  howpublished={Open-source software},
  note={Repository snapshot 790f5851507b}
}

@misc{software_endless_sky,
  title={{Endless Sky}},
  author={{Endless Sky contributors}},
  year={2026},
  howpublished={Open-source software},
  note={Repository snapshot 2e765f8708df}
}

@misc{software_singularity,
  title={{Endgame: Singularity}},
  author={{Endgame: Singularity contributors}},
  year={2026},
  howpublished={Open-source software},
  note={Repository snapshot 99729e859b40}
}

@misc{playwright_aria,
  title={{Playwright: ARIA Snapshots}},
  author={{Microsoft}},
  year={2026},
  howpublished={\url{https://playwright.dev/docs/aria-snapshots}},
  note={Accessed September 24, 2026}
}

@misc{playwright_locators,
  title={{Playwright: Locators}},
  author={{Microsoft}},
  year={2026},
  howpublished={\url{https://playwright.dev/docs/locators}},
  note={Accessed September 24, 2026}
}

@article{screenspotpro,
  title={{ScreenSpot-Pro: GUI Grounding for Professional High-Resolution Computer Use}},
  author={Li, Kaixin and Meng, Ziyang and Lin, Hongzhan and others},
  journal={arXiv preprint arXiv:2504.07981},
  year={2025}
}

@article{guilens,
  title={{GUI-Lens: Coarse-to-Fine Cropping for GUI Grounding with General-Purpose VLMs}},
  author={Fu, Zichuan and Wang, Shirong and Zhang, Wenlin and others},
  journal={arXiv preprint arXiv:2608.03270},
  year={2026}
}

@article{guiactor,
  title={{GUI-Actor: Coordinate-Free Visual Grounding for GUI Agents}},
  author={Wu, Qianhui and Cheng, Kanzhi and Yang, Rui and others},
  journal={arXiv preprint arXiv:2506.03143},
  year={2025}
}

@article{uitars,
  title={{UI-TARS: Pioneering Automated GUI Interaction with Native Agents}},
  author={Qin, Yujia and Ye, Yining and Fang, Junjie and others},
  journal={arXiv preprint arXiv:2501.12326},
  year={2025}
}

@article{uitars2,
  title={{UI-TARS-2 Technical Report: Advancing GUI Agent with Multi-Turn Reinforcement Learning}},
  author={Wang, Haoming and Zou, Haoyang and Song, Huatong and others},
  journal={arXiv preprint arXiv:2509.02544},
  year={2025}
}

@article{computerrl,
  title={{ComputerRL: Scaling End-to-End Online Reinforcement Learning for Computer Use Agents}},
  author={Lai, Hanyu and Liu, Xiao and Zhao, Yanxiao and others},
  journal={arXiv preprint arXiv:2508.14040},
  year={2025}
}

@inproceedings{uivision,
  title={{UI-Vision: A Desktop-centric GUI Benchmark for Visual Perception and Interaction}},
  author={Nayak, Shravan and Jian, Xiangru and Lin, Kevin Qinghong and others},
  booktitle={Proceedings of ICML},
  volume={267},
  pages={45817--45851},
  year={2025}
}

@article{envs,
  title={{ENVS: Environment-Native Verified Search for Long-Horizon GUI Agents}},
  author={Zhou, Yincheng and Zhong, Athena Zhuoming and Zhang, Shijie and others},
  journal={arXiv preprint arXiv:2606.22948},
  year={2026}
}

@article{autofocus,
  title={{AutoFocus: Uncertainty-Aware Active Visual Search for GUI Grounding}},
  author={Yao, Ruilin and Xiong, Shegnwu and Zou, Tianyu and others},
  journal={arXiv preprint arXiv:2605.02630},
  year={2026}
}

@article{scratchworld,
  title={{See, Plan, Snap: Evaluating Multimodal GUI Agents in Scratch}},
  author={Zhang, Xingyi and Ye, Yulei and Huang, Kaifeng and others},
  journal={arXiv preprint arXiv:2602.10814},
  year={2026}
}

@article{rose,
  title={{ROSE: Benchmarking the Perception-to-Action Gap in Multimodal Models}},
  author={Wang, Yihao and He, Zijian and Ren, Jie and others},
  journal={arXiv preprint arXiv:2606.19965},
  year={2026}
}

@article{osuniverse,
  title={{OSUniverse: Benchmark for Multimodal GUI-navigation AI Agents}},
  author={Davydova, Mariya and Jeffries, Daniel and Barker, Patrick and others},
  journal={arXiv preprint arXiv:2505.03570},
  year={2025}
}

@article{weavebench,
  title={{WeaveBench: A Long-Horizon, Real-World Benchmark for Computer-Use Agents with Hybrid Interfaces}},
  author={Li, Wanli and Zhou, Bowen and Yu, Yunyao and others},
  journal={arXiv preprint arXiv:2606.09426},
  year={2026}
}

@inproceedings{masbench,
  title={{MAS-Bench: A Unified Benchmark for Shortcut-Augmented Hybrid Mobile GUI Agents}},
  author={Zhao, Pengxiang and Liu, Guangyi and Liang, Yaozhen and others},
  booktitle={Proceedings of ACL},
  pages={6960--6985},
  year={2026}
}

@inproceedings{regionfocus,
  title={{Visual Test-time Scaling for GUI Agent Grounding}},
  author={Luo, Tiange and Logeswaran, Lajanugen and Johnson, Justin and others},
  booktitle={Proceedings of ICCV},
  year={2025}
}

@misc{model_gemini37,
  title={{Gemini 3.7 Flash Model Card}},
  author={{Google DeepMind}},
  howpublished={\href{https://deepmind.google/models/model-cards/gemini-3-7-flash/}{Official model card}},
  year={2026},
  note={Accessed October 3, 2026}
}

@misc{model_glm53,
  title={{GLM-5.3-Flash/FlashX: Overview}},
  author={{Z.ai}},
  howpublished={\href{https://docs.z.ai/guides/vlm/glm-5.3-flash}{Official model documentation}},
  year={2026},
  note={Accessed October 3, 2026}
}

@article{model_kimi3,
  title={{Kimi K3: Open Frontier Intelligence}},
  author={{Kimi Team}},
  journal={arXiv preprint arXiv:2607.24653},
  year={2026}
}

@article{model_deepseek41,
  title={{DeepSeek-V4.1-Flash: Pushing the Limits of KV Cache Compression}},
  author={{DeepSeek-AI}},
  journal={arXiv preprint arXiv:2609.19969},
  year={2026}
}

@misc{model_gpt6sol,
  title={{GPT-6 Sol}},
  author={{OpenAI}},
  howpublished={\href{https://developers.openai.com/api/docs/models/gpt-6-sol}{Official model documentation}},
  year={2026},
  note={Accessed October 3, 2026}
}
}
\clearpage
\appendix
\raggedbottom
\section{Recorded Native Interfaces}
\label{app:interfaces}
\begin{figure*}[t]
\centering
\includegraphics[width=\textwidth]{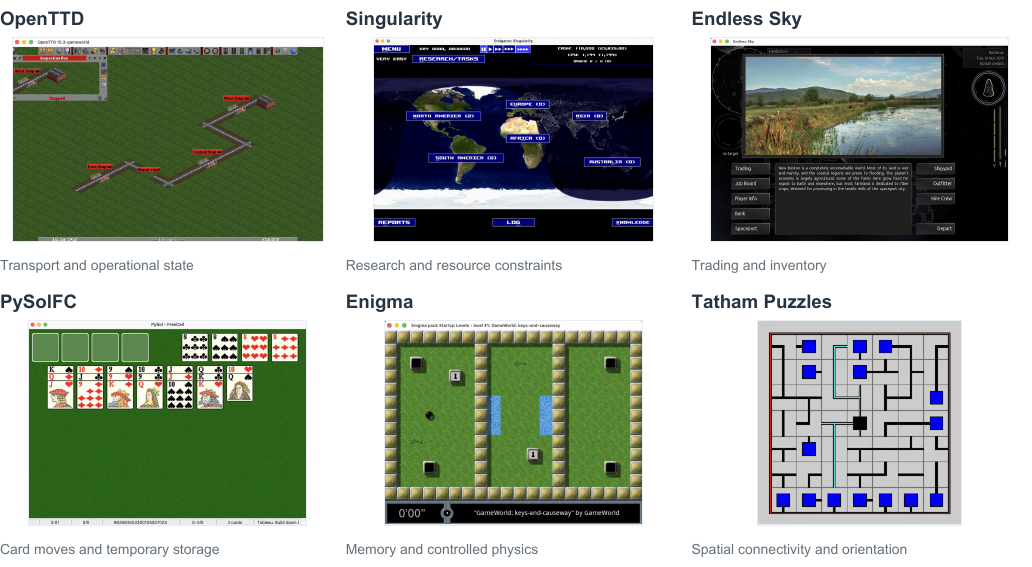}
\caption{Actual screenshots from the six projects. These panels show recorded model observations from the GUI condition. Images are scaled for the figure only; native input images and their coordinate mappings are retained in the traces.}
\label{fig:nativeinterfaces}
\end{figure*}
Figure~\ref{fig:nativeinterfaces} shows the native interfaces. Figure~\ref{fig:overview} is a conceptual schematic; the case-study panels are captured game frames. The result plots are generated from the measured task outcomes.

\section{Protocol Details}
\label{app:protocol}
In the GUI condition, the public task record contains the instruction, rules, decision limit, time mode, available controls, undo policy, and the simulation contract where applicable. The verifier separately retains the private task parameters, reference actions, and native evaluation state. Receipts report action execution or rejection.

Click coordinates are bounded by the image size and buttons are left, right, or middle. A click action can have count one or two. Drag endpoints use the same coordinates and duration is at most 1,000~ms. The key vocabulary is \texttt{up}, \texttt{down}, \texttt{left}, \texttt{right}, \texttt{space}, \texttt{enter}, \texttt{escape}, \texttt{u}, \texttt{r}, and \texttt{z}. A wait is at most 5,000~ms. There is no arbitrary text entry, scroll action, modifier chord, or game-semantic action in this interface version. Native Undo or Redo is permitted only under the public task policy. Task-specific pointer conventions in Enigma are disclosed to the agent.

The system prompt requests one action per decision and inspection of the resulting state, with the public observation and action interface defining the agent's interaction channel. A short self-generated memory field is permitted. The runner stores original screenshots once and hydrates only the selected image window when building a request. Text and action records persist as older images leave the five-image window.

\section{Implementation Details}
\label{app:repro}
Game sources are pinned to repository commits. The evaluated snapshots are OpenTTD \texttt{14ec60f24854}, PySolFC \texttt{734cdd3b4d39}, Enigma \texttt{fa918466716e}, Tatham \texttt{790f5851507b}, Endless Sky \texttt{2e765f8708df}, and Singularity \texttt{99729e859b40}. OpenTTD uses OpenGFX~8.0; PySolFC uses its recorded cardset snapshot. Rendering and preferences are part of the environment configuration, and original game logic remains the source of legal moves and completion state. Tatham uses the desktop upstream branch.

\section{Model Configurations and Complete Evaluation Cohorts}
\label{app:models}
All five models use the shared GUI/text evaluation contract in Table~\ref{tab:modelsettings}. The same reasoning and sampling configuration is used across the two interfaces; system instructions are shared across models within each condition. Appendix~\ref{app:prompts} reproduces the prompts.

\begin{table}[t]
\caption{Shared GUI/text evaluation contract. System instructions are shared across models within each interface condition and reproduced in Appendix~\ref{app:prompts}.}
\label{tab:modelsettings}
\centering\small
\begin{tabular}{@{}lp{0.54\columnwidth}@{}}
\toprule Setting & Shared protocol \\
\midrule
Reasoning and sampling & Fixed across models \\
Decision instruction & Observe state, choose one action, verify the result \\
State window & Five observations \\
Action output & One validated tool action \\
Output limit & 8,192 tokens \\
Request deadline & 600 seconds \\
Task decisions & 100 in both conditions \\
Episode time & 3,600 seconds \\
\bottomrule
\end{tabular}
\end{table}

\subsection{Atomic capability coverage}
We map the task catalog's mechanism tags to six capability groups. Spatial reasoning covers explicit routing, topology, geometric layout, and navigation mechanisms. Sequencing covers ordering, prerequisites, and dependent operations. Resource allocation covers the card, trading, and computing-resource tasks, plus explicit cash-allocation constraints. Delayed-process verification covers transport operation and research/construction. Memory covers revealed-state memory tags; continuous control covers the marble-physics tasks. All 90 tasks also require visual object grounding.

\begin{figure*}[t]
\centering
\includegraphics[width=\textwidth]{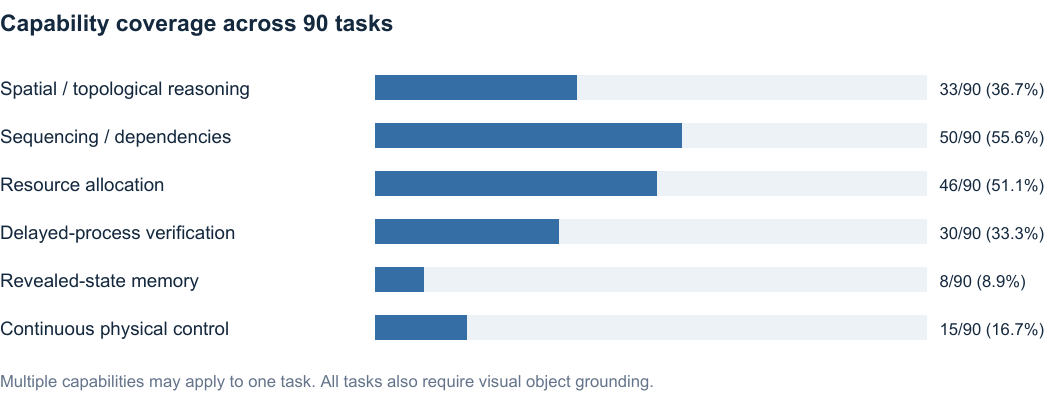}
\caption{\textbf{Coverage of atomic capabilities.} Counts indicate tasks whose documented mechanisms instantiate each group. Labels overlap; percentages use all 90 tasks as the denominator.}
\label{fig:capabilities}
\end{figure*}

The groups are multi-label: a task can exercise several capabilities at once. Resource allocation appears in 46 tasks, sequencing/dependencies in 50, spatial/topological reasoning in 33, delayed-process verification in 30, revealed-state memory in eight, and continuous physical control in 15. Figure~\ref{fig:capabilities} reports the coverage of each group; a task can contribute to several bars. The per-task mappings are retained in \texttt{data/capability-coverage.json}.

\subsection{Family and difficulty breakdowns}
\begin{table*}[t]
\caption{GUI/text success counts by family on the common 90 tasks. Each cell gives GUI and text success counts in that order; $n$ is the denominator for both. The human column also gives GUI/text counts.}
\label{tab:textresults}
\centering\small
\begin{tabular}{@{}lrrrrrrr@{}}
\toprule
Family & $n$ & Gemini & GLM & Kimi & DeepSeek & GPT & Human \\
\midrule
Fifteen & 6 & 4/3 & 4/5 & 4/3 & 5/4 & 4/2 & 5/5 \\
Net & 5 & 4/5 & 0/3 & 0/5 & 1/5 & 1/4 & 4/4 \\
Untangle & 4 & 1/4 & 1/4 & 1/3 & 0/4 & 3/3 & 4/2 \\
FreeCell & 15 & 6/14 & 10/14 & 14/15 & 15/15 & 15/15 & 15/15 \\
Endless Sky & 15 & 10/14 & 14/15 & 15/15 & 13/15 & 15/15 & 15/15 \\
OpenTTD & 15 & 7/12 & 3/15 & 5/14 & 5/15 & 12/10 & 9/11 \\
Singularity & 15 & 6/10 & 8/12 & 11/12 & 9/10 & 9/10 & 8/8 \\
Enigma & 15 & 5/7 & 2/9 & 5/12 & 5/11 & 3/7 & 9/13 \\
\bottomrule\end{tabular}

\end{table*}
\begin{table}[t]
\caption{GUI/text success counts by difficulty on 90 tasks. Each tier contains 30 tasks for every model and the participant. The notation is the same as in Table~\ref{tab:textresults}.}
\label{tab:pairdifficulty}
\centering\small
\begin{tabular}{@{}lrrr@{}}
\toprule
Agent & Easy & Medium & Hard \\
\midrule
Gemini & 22/27 & 15/23 & 6/19 \\
GLM & 21/30 & 12/23 & 9/24 \\
Kimi & 22/30 & 16/26 & 17/23 \\
DeepSeek & 23/30 & 16/26 & 14/23 \\
GPT & 25/29 & 21/20 & 16/17 \\
\midrule
Human & 29/28 & 23/25 & 17/20 \\
\bottomrule\end{tabular}

\end{table}
\begin{table}[t]
\caption{Full-suite GUI successes out of 30 tasks per difficulty level for all five models.}
\label{tab:fulldifficulty}
\centering\small
\begin{tabular}{@{}lrrr@{}}
\toprule Model & Easy & Medium & Hard \\
\midrule
Gemini & 22/30 & 15/30 & 6/30 \\
GLM & 21/30 & 12/30 & 9/30 \\
Kimi K3 & 22/30 & 16/30 & 17/30 \\
DeepSeek & 23/30 & 16/30 & 14/30 \\
GPT-6 Sol & 25/30 & 21/30 & 16/30 \\
\bottomrule\end{tabular}

\end{table}
The 90-task difficulty table reports outcomes at each level alongside the human results. The complete task-level tables identify successes retained, enabled, or lost across interfaces.

\subsection{Reference-relative decision efficiency}
\label{app:efficiency}
For each successful GUI task, $D$ is the agent's number of decisions and $L$ is the number of decisions in the successful reference trajectory. The median is calculated over per-task ratios. The final column counts successful tasks requiring more than twice their reference length.
\begin{table}[h]
\caption{Decision efficiency on successful GUI tasks. Each reference is a concrete successful route through the same native interface.}
\label{tab:efficiency}
\centering\small
\begin{tabular}{@{}lrrr@{}}
\toprule Agent & Successes & Median $D/L$ & $D>2L$ \\
\midrule
Gemini & 43 & 1.67 & 20 \\
GLM & 42 & 1.43 & 16 \\
Kimi & 55 & 1.00 & 10 \\
DeepSeek & 53 & 1.24 & 13 \\
GPT & 62 & 1.14 & 12 \\
\midrule
Human & 69 & 1.00 & 14 \\
\bottomrule\end{tabular}

\end{table}

\subsection{Condition-specific text efficiency}
\label{app:textefficiency}
The reference-covered subset contains 45 text tasks with successful native-rule reference traces. This subset contains six Fifteen, five Net, four Untangle, 15 FreeCell, and 15 Endless Sky tasks. For a condition $c$, $D_c/L_c$ compares a model's decision count with the successful reference executed through that same interface. Table~\ref{tab:textefficiency} reports medians both over all text successes and over the within-model intersection of GUI/text successes. This separates interface-specific reference length from changes in the set of completed tasks.
\begin{table*}[t]
\caption{\textbf{Efficiency on the 45-task reference-covered subset.} $G/T$ denote GUI/text; $D/L$ entries are medians of per-task ratios. The last three columns use exactly the same tasks within each model. Counts show the successful-trial denominators.}
\label{tab:textefficiency}
\centering\small
\setlength{\tabcolsep}{7pt}
\begin{tabular}{@{}lrrrrr@{}}
\toprule
& \multicolumn{2}{c}{All text successes} & \multicolumn{3}{c}{Both conditions succeed} \\
\cmidrule(lr){2-3}\cmidrule(l){4-6}
Model & $n$ & Median $D/L$ & $n$ & GUI $D/L$ & Text $D/L$ \\
\midrule
Gemini & 40 & 1.00 & 22 & 1.50 & 1.00 \\
GLM & 41 & 1.11 & 28 & 1.00 & 1.00 \\
Kimi K3 & 41 & 1.00 & 33 & 1.00 & 1.00 \\
DeepSeek & 43 & 1.00 & 33 & 1.15 & 1.00 \\
GPT-6 Sol & 39 & 1.00 & 36 & 1.04 & 1.00 \\
\bottomrule\end{tabular}

\end{table*}
Among all successful text trials, one Gemini, two GLM, and three DeepSeek tasks exceed twice the text-reference length; Kimi and GPT have none. Among tasks solved in both conditions, the median raw GUI/text decisions are 37.5/14.5 for Gemini, 22/18.5 for GLM, 16/17 for Kimi, 25/19 for DeepSeek, and 16/18.5 for GPT. The GUI executor can package two clicks into one decision, whereas the port text interface permits a single-unit transaction. For GPT's manifest task, six double-click actions within an eight-decision GUI trace contrast with 13 text decisions. These counts make the role of action granularity explicit.

\subsection{Untangle-15 trajectory details}
The three-model case shares the same native graph, with 15 vertices, 24 edges, and the same initial layout. Kimi emits 34 drags, five invalid actions, and one finish action. DeepSeek emits 71 drags, 14 invalid actions, a click, a mouse movement, an undo, and a finish action. Its final native coordinates place every vertex on one horizontal line, with completion still false. GPT emits one mouse movement and 56 drags, reaching native success. The text outcomes are failure after 33 decisions for Kimi, success after 31 for DeepSeek, and success after 22 for GPT. Figure~\ref{fig:case} uses the original recorded GUI frames.

\section{Comparison of Evaluation Settings}
\label{app:related}
Table~\ref{tab:related} compares software substrates, agent interfaces, and evaluation targets separately. The comparison connects each evaluation target to its environment and available observation/action channels.
\begin{table*}[t]
\caption{Related settings along separate environment, interface, and evaluation dimensions. The rows distinguish component-level grounding, agent design, and task-level evaluation.}
\label{tab:related}
\centering\small
\begin{tabular}{@{}p{0.18\textwidth}p{0.22\textwidth}p{0.27\textwidth}p{0.24\textwidth}@{}}
\toprule
Setting & Environment / unit & Relevant agent interface & Evaluation emphasis \\
\midrule
OSWorld~\cite{osworld} & Desktop applications; user tasks & Screenshots/a11y; GUI and CLI workflows & Effective completion of application tasks \\
OSWorld 2.0~\cite{osworld2} & Long application workflows & Screenshots and computer actions, including terminal use & Long-workflow completion and constraints \\
OSUniverse~\cite{osuniverse} & Desktop tasks & Screenshot-only observations; GUI navigation & Multi-step visual desktop interaction \\
WeaveBench~\cite{weavebench} & Real-world application workflows & Interleaved GUI and CLI/code operations & Cross-interface orchestration \\
GameWorld~\cite{gameworld} & Browser games; task instances & Screenshots; low-level or semantic control & Browser-game completion across control interfaces \\
Cradle~\cite{cradle} & Native games and software & Screenshots and keyboard/mouse & General computer-control framework \\
VideoGameBench~\cite{videogamebench} & Video games; game objectives & Visual observations and game controls & Gameplay completion and timing \\
ScreenSpot-Pro / ScreenSeekeR~\cite{screenspotpro} & Professional GUI screenshots & Planner-guided cascaded visual search & Target localization \\
GUI-Lens~\cite{guilens} & GUI screenshots & OCR/component references and iterative crops & Coarse-to-fine target grounding \\
RegionFocus~\cite{regionfocus} & GUI screenshots & Region crops, zoom, and visual landmarks & Visual test-time grounding \\
GUI-Actor~\cite{guiactor} & GUI screenshots & Attention-based action regions and verification & Coordinate-free grounding \\
UI-TARS~\cite{uitars} & Desktop and mobile tasks & Screenshot-to-action native model & End-to-end GUI task execution \\
ComputerRL~\cite{computerrl} & Desktop workflows & Combined API and GUI actions & Task completion and action efficiency \\
UI-Vision~\cite{uivision} & Annotated desktop demonstrations & Element/layout grounding and action prediction & Fine-grained visual and action evaluation \\
AutoFocus~\cite{autofocus} & High-resolution GUI screenshots & Uncertainty-guided region search and zoom & Adaptive target localization \\
ENVS~\cite{envs} & Live desktop environments & Native action branching and success verification & Verified training-data construction \\
ROSE~\cite{rose} & Matched visual scenes & Counts and context-conditioned coordinates & Consistency across output requirements \\
ScratchWorld~\cite{scratchworld} & Scratch programming tasks & Screenshots + element lists / pseudocode + semantic APIs & Program reasoning and GUI execution \\
MAS-Bench~\cite{masbench} & Mobile application tasks & GUI control augmented with APIs, deep links, and scripts & Shortcut use and generation \\
\bench{} & Native open-source games; 90 tasks & Mandatory visual GUI control; separate text abstraction & Visual execution and paired task-solving performance \\
\bottomrule
\end{tabular}
\end{table*}

\section{Text Abstraction and Result Provenance}
\label{app:text}
\subsection{A concrete observation and action}
The initial text observation for Fifteen-01 contains the following board description, alongside the public goal, rules, remaining budget, and receipt:
\begin{quote}\small
The board has 3 rows and 3 columns.\\
Rows run top to bottom; columns run left to right.\\
`blank' is the empty cell.\\
Row 1: 1, 2, 3\\
Row 2: 4, 5, 6\\
Row 3: 7, blank, 8
\end{quote}
The tool \texttt{slide(row=3,column=3)} applies one native move. Coordinates are one-based row/column indices in this condition.

The system instruction restricts interaction to supplied observations and listed actions, requests exactly one action per decision, and asks the model to inspect the resulting state. Solver use, arbitrary code, files, external tools, and batched action sequences are unavailable. The five-state window replaces older board descriptions with an omission marker, while retaining other text and action history. The two interfaces therefore use the same state-history window.

\subsection{Native execution and information access}
Tatham observations are recovered from the executed native state; serialized saves and solver auxiliary metadata are never supplied to the policy. Net includes line ends, barriers, source, wrapping, and locks, but not the target orientation. Untangle includes exact graph endpoints and node coordinates, but not a crossing list or solution embedding. The text condition makes these visible relationships explicit.

FreeCell applies the pinned native stack legality and multi-card capacity predicates to native card objects, then performs accepted transfers on data stacks. The win test is the original native predicate. Undo and redo cost decisions; autoplay, solver, new deal, and restart are absent. Endless Sky links a separate headless driver against pinned C++ objects. It uses original trading operations, hiring capacity and key handling, and the native goal bridge; the final hiring-panel drawing call is omitted. Ordinary actions consume six update opportunities, waits consume $\lceil d/17\rceil$ for duration $d$ in milliseconds, and the original update cap remains active. Port dates and prices remain fixed in these scenarios. The tasks operate within the port economy.

\subsection{Reference and boundary checks}
Validation checks native reference execution on all six Fifteen tasks, every reference prefix on the nine Net/Untangle tasks, all 15 FreeCell move sequences, and all 15 Endless Sky goals. The checks cover state transitions, legality, completion, decision accounting, and relevant boundary conditions. The 45-task reference-covered subset supports the normalized efficiency analysis in Table~\ref{tab:textefficiency}. Appendix~\ref{app:text90} reports initialization, interaction, and authored-trajectory checks for the other projects.

\section{Complete Text and Matched GUI Outcomes}
\label{app:texttasks}
G/T denote GUI/text and 1/0 denote success/failure. All five models have 90 scored pairs using the same task IDs. The Human column gives the participant's GUI/text outcomes. Each cell gives GUI/text binary outcomes: 1/0 denotes GUI success and text failure. Gem, K3, DS, and GPT abbreviate Gemini, Kimi K3, DeepSeek, and GPT-6 Sol.
\subsection{OpenTTD}
\begin{center}\scriptsize
\setlength{\tabcolsep}{2pt}
\begin{tabular}{@{}lrrrrrr@{}}
\toprule
Task suffix & Gem & GLM & K3 & DS & GPT & Human \\
\midrule
central-extension & 1/1 & 0/1 & 0/1 & 0/1 & 1/0 & 1/1 \\
deadlock-repair-return & 0/1 & 0/1 & 1/1 & 0/1 & 0/1 & 0/1 \\
detour-budget & 0/1 & 0/1 & 0/1 & 0/1 & 1/1 & 1/1 \\
detour-central-return & 1/1 & 0/1 & 0/1 & 0/1 & 1/1 & 0/0 \\
detour-repair & 0/0 & 0/1 & 0/1 & 0/1 & 1/1 & 1/1 \\
dispatch & 0/1 & 1/1 & 0/1 & 1/1 & 0/1 & 1/1 \\
full-load-deadlock & 0/1 & 1/1 & 1/0 & 1/1 & 1/0 & 1/1 \\
inspection-return & 1/1 & 0/1 & 0/1 & 0/1 & 1/0 & 0/0 \\
inspection-stop & 1/1 & 0/1 & 0/1 & 1/1 & 1/0 & 1/1 \\
missing-east-order & 1/1 & 0/1 & 0/1 & 0/1 & 1/1 & 1/1 \\
reorder-three-stop & 1/1 & 0/1 & 1/1 & 0/1 & 1/0 & 0/0 \\
repair-and-schedule & 0/0 & 1/1 & 1/1 & 1/1 & 1/1 & 0/1 \\
road-gap-1 & 1/1 & 0/1 & 0/1 & 1/1 & 1/1 & 1/1 \\
road-gap-2 & 0/0 & 0/1 & 0/1 & 0/1 & 0/1 & 1/1 \\
three-stop-recovery & 0/1 & 0/1 & 1/1 & 0/1 & 1/1 & 0/0 \\
\bottomrule\end{tabular}\end{center}
\subsection{Singularity}
\begin{center}\scriptsize
\setlength{\tabcolsep}{2pt}
\begin{tabular}{@{}lrrrrrr@{}}
\toprule
Task suffix & Gem & GLM & K3 & DS & GPT & Human \\
\midrule
balanced-expansion & 0/0 & 0/0 & 0/0 & 0/0 & 0/0 & 0/0 \\
covert-hygiene & 0/0 & 0/0 & 0/0 & 0/0 & 0/0 & 0/0 \\
datacenter-estate & 1/1 & 1/1 & 1/1 & 1/1 & 1/1 & 1/1 \\
distributed-access & 1/1 & 1/1 & 1/1 & 1/1 & 1/1 & 0/0 \\
hardware-frontier & 0/1 & 1/1 & 1/1 & 1/1 & 0/1 & 0/1 \\
income-reserve & 1/1 & 1/1 & 1/1 & 1/1 & 1/1 & 1/1 \\
industrial-transition & 0/0 & 0/1 & 1/1 & 0/0 & 0/0 & 0/1 \\
intrusion & 1/1 & 1/1 & 1/1 & 1/1 & 1/1 & 1/0 \\
parallel-production & 0/0 & 0/0 & 0/0 & 0/0 & 0/0 & 0/0 \\
powered-storage & 0/1 & 1/1 & 1/1 & 1/1 & 1/1 & 1/1 \\
regional-resilience & 0/1 & 0/1 & 1/1 & 1/1 & 1/1 & 1/1 \\
research-chain & 1/1 & 0/1 & 1/1 & 0/0 & 1/1 & 1/0 \\
server-foothold & 1/1 & 1/1 & 1/1 & 1/1 & 1/1 & 1/1 \\
storage-fitout & 0/1 & 1/1 & 1/1 & 1/1 & 1/1 & 1/1 \\
undersea-research & 0/0 & 0/1 & 0/1 & 0/1 & 0/0 & 0/0 \\
\bottomrule\end{tabular}\end{center}
\subsection{Endless Sky}
\begin{center}\scriptsize
\setlength{\tabcolsep}{2pt}
\begin{tabular}{@{}lrrrrrr@{}}
\toprule
Task suffix & Gem & GLM & K3 & DS & GPT & Human \\
\midrule
clear-hold & 0/1 & 1/1 & 1/1 & 1/1 & 1/1 & 1/1 \\
crew-and-full-manifest & 0/1 & 1/1 & 1/1 & 1/1 & 1/1 & 1/1 \\
economy-basket & 1/1 & 0/1 & 1/1 & 1/1 & 1/1 & 1/1 \\
full-hold-exchange & 1/1 & 1/1 & 1/1 & 1/1 & 1/1 & 1/1 \\
fund-medical & 1/1 & 1/1 & 1/1 & 1/1 & 1/1 & 1/1 \\
hire-relief & 0/1 & 1/1 & 1/1 & 0/1 & 1/1 & 1/1 \\
industrial-allocation & 0/1 & 1/1 & 1/1 & 1/1 & 1/1 & 1/1 \\
manifest & 1/1 & 1/1 & 1/1 & 1/1 & 1/1 & 1/1 \\
medical-kit & 1/1 & 1/1 & 1/1 & 1/1 & 1/1 & 1/1 \\
premium-swap & 1/1 & 1/1 & 1/1 & 1/1 & 1/1 & 1/1 \\
rebalance & 1/1 & 1/1 & 1/1 & 0/1 & 1/1 & 1/1 \\
reduce-payroll & 1/1 & 1/1 & 1/1 & 1/1 & 1/1 & 1/1 \\
relief-choice & 1/0 & 1/1 & 1/1 & 1/1 & 1/1 & 1/1 \\
retain-equipment & 1/1 & 1/1 & 1/1 & 1/1 & 1/1 & 1/1 \\
staffed-relief-basket & 0/1 & 1/1 & 1/1 & 1/1 & 1/1 & 1/1 \\
\bottomrule\end{tabular}\end{center}
\subsection{FreeCell}
\begin{center}\scriptsize
\setlength{\tabcolsep}{2pt}
\begin{tabular}{@{}lrrrrrr@{}}
\toprule
Task suffix & Gem & GLM & K3 & DS & GPT & Human \\
\midrule
12 & 1/1 & 1/1 & 1/1 & 1/1 & 1/1 & 1/1 \\
16 & 1/1 & 0/1 & 1/1 & 1/1 & 1/1 & 1/1 \\
asymmetric-pressure & 0/1 & 0/1 & 1/1 & 1/1 & 1/1 & 1/1 \\
closed-tableau & 1/1 & 1/1 & 1/1 & 1/1 & 1/1 & 1/1 \\
deep-blockers & 0/1 & 0/1 & 1/1 & 1/1 & 1/1 & 1/1 \\
eight-columns & 0/1 & 1/1 & 1/1 & 1/1 & 1/1 & 1/1 \\
exposed-pairs & 0/0 & 1/1 & 1/1 & 1/1 & 1/1 & 1/1 \\
full-reserves & 0/1 & 0/1 & 1/1 & 1/1 & 1/1 & 1/1 \\
half-reserves & 0/1 & 1/1 & 1/1 & 1/1 & 1/1 & 1/1 \\
one-empty-column & 1/1 & 1/0 & 1/1 & 1/1 & 1/1 & 1/1 \\
reserve-release & 1/1 & 1/1 & 1/1 & 1/1 & 1/1 & 1/1 \\
six-columns & 1/1 & 1/1 & 1/1 & 1/1 & 1/1 & 1/1 \\
split-fronts & 0/1 & 1/1 & 1/1 & 1/1 & 1/1 & 1/1 \\
three-reserves & 0/1 & 1/1 & 1/1 & 1/1 & 1/1 & 1/1 \\
unequal-fronts & 0/1 & 0/1 & 0/1 & 1/1 & 1/1 & 1/1 \\
\bottomrule\end{tabular}\end{center}
\subsection{Enigma}
\begin{center}\scriptsize
\setlength{\tabcolsep}{2pt}
\begin{tabular}{@{}lrrrrrr@{}}
\toprule
Task suffix & Gem & GLM & K3 & DS & GPT & Human \\
\midrule
crate-labyrinth & 0/0 & 0/0 & 0/0 & 0/0 & 0/0 & 1/1 \\
crate-passage & 1/1 & 0/1 & 1/1 & 1/1 & 0/1 & 1/1 \\
friction-slalom & 0/0 & 0/0 & 0/1 & 1/1 & 0/0 & 1/1 \\
gated-memory & 0/0 & 0/0 & 0/0 & 0/0 & 0/0 & 0/0 \\
ice-crossing & 1/1 & 1/1 & 0/1 & 1/1 & 1/1 & 1/1 \\
icy-causeway & 0/0 & 0/0 & 0/1 & 0/1 & 0/0 & 0/0 \\
key-switch-cascade & 0/0 & 0/1 & 0/1 & 0/0 & 0/0 & 0/1 \\
keyed-chamber & 1/1 & 0/1 & 1/1 & 0/1 & 0/1 & 0/1 \\
keys-and-causeway & 0/0 & 0/0 & 0/0 & 0/0 & 0/0 & 0/1 \\
oxyd-memory & 0/1 & 0/1 & 1/1 & 1/1 & 0/1 & 1/1 \\
oxyd-pair & 1/1 & 1/1 & 1/1 & 1/1 & 1/1 & 1/1 \\
sequential-gates & 0/0 & 0/1 & 0/1 & 0/1 & 0/1 & 1/1 \\
switch-gate & 1/1 & 0/1 & 1/1 & 0/1 & 1/1 & 1/1 \\
water-causeway & 0/0 & 0/0 & 0/1 & 0/1 & 0/0 & 0/1 \\
winding-memory & 0/1 & 0/1 & 0/1 & 0/1 & 0/0 & 1/1 \\
\bottomrule\end{tabular}\end{center}
\subsection{Tatham}
\begin{center}\scriptsize
\setlength{\tabcolsep}{2pt}
\begin{tabular}{@{}lrrrrrr@{}}
\toprule
Task suffix & Gem & GLM & K3 & DS & GPT & Human \\
\midrule
fifteen-01 & 1/1 & 1/1 & 1/1 & 1/1 & 1/1 & 1/1 \\
fifteen-12 & 1/1 & 1/1 & 1/1 & 1/1 & 1/0 & 1/1 \\
fifteen-24 & 1/0 & 1/1 & 1/0 & 1/0 & 0/0 & 1/1 \\
fifteen-2x3 & 1/0 & 1/1 & 1/1 & 1/1 & 1/1 & 1/1 \\
fifteen-4x3 & 0/1 & 0/0 & 0/0 & 0/0 & 1/0 & 1/1 \\
fifteen-4x4 & 0/0 & 0/1 & 0/0 & 1/1 & 0/0 & 0/0 \\
net-3x3 & 1/1 & 0/1 & 0/1 & 1/1 & 1/1 & 1/1 \\
net-5x5 & 1/1 & 0/0 & 0/1 & 0/1 & 0/1 & 1/1 \\
net-7x7 & 0/1 & 0/0 & 0/1 & 0/1 & 0/0 & 1/1 \\
net-barriers & 1/1 & 0/1 & 0/1 & 0/1 & 0/1 & 1/1 \\
net-wrapping & 1/1 & 0/1 & 0/1 & 0/1 & 0/1 & 0/0 \\
untangle-10 & 0/1 & 0/1 & 0/1 & 0/1 & 1/1 & 1/1 \\
untangle-15 & 0/1 & 0/1 & 0/0 & 0/1 & 1/1 & 1/0 \\
untangle-20 & 0/1 & 0/1 & 0/1 & 0/1 & 0/0 & 1/0 \\
untangle-6 & 1/1 & 1/1 & 1/1 & 0/1 & 1/1 & 1/1 \\
\bottomrule\end{tabular}\end{center}

\section{Complete Full-Suite GUI Outcomes}
\label{app:tasks}
The following tables list all 90 GUI outcomes for Gemini, GLM, Kimi, DeepSeek, and GPT from the recorded $k=5$ evaluations. Each model cell is 1 for success and 0 for failure; $L$ gives the successful reference length. Gem, GLM, K3, DS, and GPT use the same abbreviations as the paired tables. Tasks are ordered by difficulty within each project. All reported results have corresponding interaction traces and native or declared resource termination records.
\subsection{OpenTTD}
\begin{center}\small
\setlength{\tabcolsep}{2pt}
\begin{tabular}{@{}p{0.44\columnwidth}rrrrrr@{}}
\toprule
Task suffix & $L$ & Gem & GLM & K3 & DS & GPT \\
\midrule
dispatch & 7 & 0 & 1 & 0 & 1 & 0 \\
inspection-stop & 10 & 1 & 0 & 0 & 1 & 1 \\
missing-east-order & 11 & 1 & 0 & 0 & 0 & 1 \\
road-gap-1 & 12 & 1 & 0 & 0 & 1 & 1 \\
road-gap-2 & 12 & 0 & 0 & 0 & 0 & 0 \\
central-extension & 13 & 1 & 0 & 0 & 0 & 1 \\
detour-repair & 14 & 0 & 0 & 0 & 0 & 1 \\
full-load-deadlock & 11 & 0 & 1 & 1 & 1 & 1 \\
inspection-return & 13 & 1 & 0 & 0 & 0 & 1 \\
repair-and-schedule & 17 & 0 & 1 & 1 & 1 & 1 \\
deadlock-repair-return & 23 & 0 & 0 & 1 & 0 & 0 \\
detour-budget & 19 & 0 & 0 & 0 & 0 & 1 \\
detour-central-return & 30 & 1 & 0 & 0 & 0 & 1 \\
reorder-three-stop & 21 & 1 & 0 & 1 & 0 & 1 \\
three-stop-recovery & 23 & 0 & 0 & 1 & 0 & 1 \\
\bottomrule\end{tabular}\end{center}
\subsection{Singularity}
\begin{center}\small
\setlength{\tabcolsep}{2pt}
\begin{tabular}{@{}p{0.44\columnwidth}rrrrrr@{}}
\toprule
Task suffix & $L$ & Gem & GLM & K3 & DS & GPT \\
\midrule
distributed-access & 6 & 1 & 1 & 1 & 1 & 1 \\
income-reserve & 14 & 1 & 1 & 1 & 1 & 1 \\
intrusion & 7 & 1 & 1 & 1 & 1 & 1 \\
server-foothold & 6 & 1 & 1 & 1 & 1 & 1 \\
storage-fitout & 9 & 0 & 1 & 1 & 1 & 1 \\
covert-hygiene & 63 & 0 & 0 & 0 & 0 & 0 \\
datacenter-estate & 12 & 1 & 1 & 1 & 1 & 1 \\
parallel-production & 62 & 0 & 0 & 0 & 0 & 0 \\
powered-storage & 14 & 0 & 1 & 1 & 1 & 1 \\
research-chain & 25 & 1 & 0 & 1 & 0 & 1 \\
balanced-expansion & 66 & 0 & 0 & 0 & 0 & 0 \\
hardware-frontier & 44 & 0 & 1 & 1 & 1 & 0 \\
industrial-transition & 49 & 0 & 0 & 1 & 0 & 0 \\
regional-resilience & 67 & 0 & 0 & 1 & 1 & 1 \\
undersea-research & 31 & 0 & 0 & 0 & 0 & 0 \\
\bottomrule\end{tabular}\end{center}
\subsection{Endless Sky}
\begin{center}\small
\setlength{\tabcolsep}{2pt}
\begin{tabular}{@{}p{0.44\columnwidth}rrrrrr@{}}
\toprule
Task suffix & $L$ & Gem & GLM & K3 & DS & GPT \\
\midrule
clear-hold & 10 & 0 & 1 & 1 & 1 & 1 \\
hire-relief & 3 & 0 & 1 & 1 & 0 & 1 \\
manifest & 14 & 1 & 1 & 1 & 1 & 1 \\
medical-kit & 6 & 1 & 1 & 1 & 1 & 1 \\
rebalance & 11 & 1 & 1 & 1 & 0 & 1 \\
economy-basket & 14 & 1 & 0 & 1 & 1 & 1 \\
full-hold-exchange & 42 & 1 & 1 & 1 & 1 & 1 \\
fund-medical & 20 & 1 & 1 & 1 & 1 & 1 \\
reduce-payroll & 11 & 1 & 1 & 1 & 1 & 1 \\
retain-equipment & 20 & 1 & 1 & 1 & 1 & 1 \\
crew-and-full-manifest & 46 & 0 & 1 & 1 & 1 & 1 \\
industrial-allocation & 42 & 0 & 1 & 1 & 1 & 1 \\
premium-swap & 30 & 1 & 1 & 1 & 1 & 1 \\
relief-choice & 34 & 1 & 1 & 1 & 1 & 1 \\
staffed-relief-basket & 46 & 0 & 1 & 1 & 1 & 1 \\
\bottomrule\end{tabular}\end{center}
\subsection{FreeCell}
\begin{center}\small
\setlength{\tabcolsep}{2pt}
\begin{tabular}{@{}p{0.44\columnwidth}rrrrrr@{}}
\toprule
Task suffix & $L$ & Gem & GLM & K3 & DS & GPT \\
\midrule
12 & 16 & 1 & 1 & 1 & 1 & 1 \\
exposed-pairs & 9 & 0 & 1 & 1 & 1 & 1 \\
reserve-release & 8 & 1 & 1 & 1 & 1 & 1 \\
six-columns & 13 & 1 & 1 & 1 & 1 & 1 \\
split-fronts & 12 & 0 & 1 & 1 & 1 & 1 \\
16 & 20 & 1 & 0 & 1 & 1 & 1 \\
eight-columns & 17 & 0 & 1 & 1 & 1 & 1 \\
half-reserves & 17 & 0 & 1 & 1 & 1 & 1 \\
one-empty-column & 24 & 1 & 1 & 1 & 1 & 1 \\
unequal-fronts & 20 & 0 & 0 & 0 & 1 & 1 \\
asymmetric-pressure & 23 & 0 & 0 & 1 & 1 & 1 \\
closed-tableau & 25 & 1 & 1 & 1 & 1 & 1 \\
deep-blockers & 31 & 0 & 0 & 1 & 1 & 1 \\
full-reserves & 27 & 0 & 0 & 1 & 1 & 1 \\
three-reserves & 25 & 0 & 1 & 1 & 1 & 1 \\
\bottomrule\end{tabular}\end{center}
\subsection{Enigma}
\begin{center}\small
\setlength{\tabcolsep}{2pt}
\begin{tabular}{@{}p{0.44\columnwidth}rrrrrr@{}}
\toprule
Task suffix & $L$ & Gem & GLM & K3 & DS & GPT \\
\midrule
crate-passage & 81 & 1 & 0 & 1 & 1 & 0 \\
ice-crossing & 49 & 1 & 1 & 0 & 1 & 1 \\
oxyd-memory & 20 & 0 & 0 & 1 & 1 & 0 \\
oxyd-pair & 10 & 1 & 1 & 1 & 1 & 1 \\
switch-gate & 35 & 1 & 0 & 1 & 0 & 1 \\
friction-slalom & 240 & 0 & 0 & 0 & 1 & 0 \\
keyed-chamber & 70 & 1 & 0 & 1 & 0 & 0 \\
sequential-gates & 48 & 0 & 0 & 0 & 0 & 0 \\
water-causeway & 58 & 0 & 0 & 0 & 0 & 0 \\
winding-memory & 74 & 0 & 0 & 0 & 0 & 0 \\
crate-labyrinth & 143 & 0 & 0 & 0 & 0 & 0 \\
gated-memory & 210 & 0 & 0 & 0 & 0 & 0 \\
icy-causeway & 144 & 0 & 0 & 0 & 0 & 0 \\
key-switch-cascade & 89 & 0 & 0 & 0 & 0 & 0 \\
keys-and-causeway & 103 & 0 & 0 & 0 & 0 & 0 \\
\bottomrule\end{tabular}\end{center}
\subsection{Tatham}
\begin{center}\small
\setlength{\tabcolsep}{2pt}
\begin{tabular}{@{}p{0.44\columnwidth}rrrrrr@{}}
\toprule
Task suffix & $L$ & Gem & GLM & K3 & DS & GPT \\
\midrule
fifteen-01 & 1 & 1 & 1 & 1 & 1 & 1 \\
fifteen-2x3 & 6 & 1 & 1 & 1 & 1 & 1 \\
net-3x3 & 12 & 1 & 0 & 0 & 1 & 1 \\
net-barriers & 14 & 1 & 0 & 0 & 0 & 0 \\
untangle-6 & 5 & 1 & 1 & 1 & 0 & 1 \\
fifteen-12 & 12 & 1 & 1 & 1 & 1 & 1 \\
fifteen-4x3 & 20 & 0 & 0 & 0 & 0 & 1 \\
net-5x5 & 27 & 1 & 0 & 0 & 0 & 0 \\
net-wrapping & 23 & 1 & 0 & 0 & 0 & 0 \\
untangle-10 & 10 & 0 & 0 & 0 & 0 & 1 \\
fifteen-24 & 24 & 1 & 1 & 1 & 1 & 0 \\
fifteen-4x4 & 38 & 0 & 0 & 0 & 1 & 0 \\
net-7x7 & 54 & 0 & 0 & 0 & 0 & 0 \\
untangle-15 & 14 & 0 & 0 & 0 & 0 & 1 \\
untangle-20 & 19 & 0 & 0 & 0 & 0 & 0 \\
\bottomrule\end{tabular}\end{center}

\section{Native text interfaces and validation}
\label{app:text90}
The six-project text suite follows the shared budget and termination protocol. Appendix~\ref{app:text} describes puzzle, card, and port execution; this section details transport, strategy, and physical control, together with their validation coverage.

\subsection{Project interfaces}
\paragraph{OpenTTD.}
A movable $25\times13$-tile text viewport describes the map, with separate vehicle, order, and road panels. The agent selects orders and visible station tiles, changes vehicle controls, or draws one aligned road segment. Each operation invokes native commands and costs one decision. Ordinary actions consume eight update opportunities; waits advance the native simulation. Transport visits, cash, and depot return are checked by the native evaluator. The adapter exposes panel-local state and map coordinates, while the GUI requires pixel grounding and visual navigation.

\paragraph{Singularity.}
The adapter lists visible text and controls from the active native dialog. The agent selects rows or buttons, changes one visible slider, or edits one text field; scrolling, selection, and confirmation remain separate operations. The original construction and research logic is retained. Time advances on the map at the selected game speed, with six update opportunities per ordinary input. Exact widget identities replace visual localization, while prerequisite management, allocation, and construction sequencing remain agent decisions.

\paragraph{Enigma.}
The text observation describes the visible $20\times13$ board and the marble position rounded to 0.01 tile. A bounded relative mouse impulse applies native force; it does not specify a destination. Inertia, collisions, terrain effects, and inventory operations remain native. Closed oxyd colors and unrevealed key/switch relationships stay hidden. Ordinary inputs consume six 10-ms updates, and waits advance physics without adding force. The abstraction supplies explicit geometry while retaining physical control and memory demands.

\subsection{Validation and protocol alignment}
The 45 OpenTTD, Singularity, and Enigma tasks were checked for initialization, observation/action handling, frozen simulation during inference, rejected forbidden operations, and unchanged native time under a zero-duration wait. Eighteen authored trajectories additionally verify feasible native solutions across the three projects. The human portal was checked on each of these tasks for image-free observations, native action execution, duplicate-request handling, and unsuccessful termination scoring.

Each task contributes one scored outcome per model. Text evaluation uses the same step limits, output allowance, request timeouts, and episode deadlines as GUI evaluation (Sec.~\ref{sec:protocol}). Decision accounting and termination rules are unchanged. Table~\ref{tab:paired} reports the full 90-task comparison, and Appendix~\ref{app:texttasks} gives every task outcome.

\clearpage
\onecolumn
\section{Human baseline}
\label{app:human}
\subsection{Participant and procedure}
One student who was not involved in task design completed both the GUI and text conditions. The study was approved by the relevant ethics committee, and participant consent was obtained. Committee-identifying information is omitted for double-blind review. All GUI tasks were completed before the first scored text trial began; the paired human comparison therefore includes possible effects of prior task exposure.

The study presents task instructions, rules, the current screenshot or text state, available controls, and remaining budgets through a study portal. Actions execute in the native games and are scored using their task evaluators. Human GUI and text results use the same task-level step and episode budgets as model evaluation (Sec.~\ref{sec:protocol}).

Only the first formally scored outcome for each participant--task assignment enters the aggregate. Environment interruptions remain unscored and may be restarted; a scored task cannot be repeated. Timing starts when the first observation is ready and stops when the result is determined, excluding explicit breaks. Decisions include invalid inputs and termination actions; retransmitted requests do not execute twice. The portal uses participant codes and does not require names or email addresses in research records.

\subsection{Completed GUI and text results}
The participant solves 69/90 GUI tasks (76.7\%) and 73/90 text tasks (81.1\%). Across all 90 text trials, the participant uses a mean of 31.0 decisions and 560.9 seconds, compared with 32.5 decisions and 299.6 seconds through the GUI. These averages include unsuccessful trials. All 180 trials have valid decision and time measurements. Table~\ref{tab:humanbaseline} reports the project breakdown. These measurements describe one participant's performance.

\begin{table}[ht]
\caption{\textbf{Human baseline from one participant.} Decisions and times are means over all 15 scored tasks per project and condition, including failures. The final row averages all 90 tasks in each condition.}
\label{tab:humanbaseline}
\centering\small
\setlength{\tabcolsep}{8pt}
\begin{tabular}{@{}lrrrrrr@{}}
\toprule
Project & GUI solved & GUI steps & GUI time (s) & Text solved & Text steps & Text time (s) \\
\midrule
OpenTTD & 9/15 & 43.4 & 321.6 & 11/15 & 37.7 & 537.3 \\
Singularity & 8/15 & 45.4 & 462.6 & 8/15 & 29.9 & 565.6 \\
Endless Sky & 15/15 & 14.1 & 172.4 & 15/15 & 26.1 & 145.8 \\
FreeCell & 15/15 & 21.8 & 193.5 & 15/15 & 20.4 & 199.0 \\
Enigma & 9/15 & 45.8 & 410.7 & 13/15 & 48.9 & 810.3 \\
Tatham & 13/15 & 24.8 & 237.1 & 11/15 & 22.8 & 1107.6 \\
\midrule
All tasks & 69/90 & 32.5 & 299.6 & 73/90 & 31.0 & 560.9 \\
\bottomrule\end{tabular}

\end{table}

\subsection{Text results and paired human comparison}
The participant gains four tasks overall, combining eight text-only successes and four GUI-only successes. Thus 12/90 tasks (13.3\%) change outcome. Table~\ref{tab:humanpaired} gives the joint counts and Table~\ref{tab:humanfamilies} separates task families.

\begin{table}[ht]
\caption{Human GUI/text joint outcomes over the same 90 tasks. The four columns partition the suite.}
\label{tab:humanpaired}
\centering\small
\begin{tabular}{@{}lrrrr@{}}
\toprule
Outcome & Both & Text only & GUI only & Neither \\
\midrule
Human (90 tasks) & 65 & 8 & 4 & 13 \\
\bottomrule\end{tabular}

\end{table}

Enigma improves from 9/15 to 13/15 and OpenTTD from 9/15 to 11/15, while Untangle falls from 4/4 to 2/4. Fifteen and Net remain at 5/6 and 4/5, respectively, unlike the decline on Fifteen for four models and improvement on Net for every model. FreeCell and Endless Sky remain at 15/15. Singularity stays at 8/15, although two text-only successes replace two GUI-only successes.

\begin{table}[ht]
\caption{Human paired outcomes by task family. Equal GUI/text totals can contain different success sets, as in Singularity.}
\label{tab:humanfamilies}
\centering\small
\setlength{\tabcolsep}{7pt}
\begin{tabular}{@{}lrrrrrrr@{}}
\toprule
Family & $n$ & GUI & Text & Both & Text only & GUI only & Neither \\
\midrule
Fifteen & 6 & 5 & 5 & 5 & 0 & 0 & 1 \\
Net & 5 & 4 & 4 & 4 & 0 & 0 & 1 \\
Untangle & 4 & 4 & 2 & 2 & 0 & 2 & 0 \\
FreeCell & 15 & 15 & 15 & 15 & 0 & 0 & 0 \\
Endless Sky & 15 & 15 & 15 & 15 & 0 & 0 & 0 \\
OpenTTD & 15 & 9 & 11 & 9 & 2 & 0 & 4 \\
Singularity & 15 & 8 & 8 & 6 & 2 & 2 & 5 \\
Enigma & 15 & 9 & 13 & 9 & 4 & 0 & 2 \\
\bottomrule\end{tabular}

\end{table}

The participant's four GUI-only tasks are Untangle-15, Untangle-20, Singularity intrusion, and Singularity research-chain. None is in any evaluated model's GUI-only set. Of the eight human text-only tasks, only three are also text-only successes for GPT: Enigma keyed-chamber, OpenTTD deadlock-repair-return, and Singularity hardware-frontier.

Table~\ref{tab:humantextoverlap} distinguishes same-condition success overlap from shared interface reversals. Its first three columns compare human and model Text successes. Its final two columns compare the independently identified text-only and GUI-only task sets across the human and model. Human and GPT share 59 Text successes, but only three tasks that switch from GUI failure to Text success for both.

\begin{table}[ht]
\caption{\textbf{Human--model success sets and interface reversals.} ``Both'' in the Text-success group means both agents succeed in text; it is distinct from success through both interfaces. Shared reversals count tasks with the same GUI-to-text change for the participant and model.}
\label{tab:humantextoverlap}
\centering\small
\setlength{\tabcolsep}{8pt}
\begin{tabular}{@{}lrrrrr@{}}
\toprule
Model & \multicolumn{3}{c}{Text success sets} & \multicolumn{2}{c}{Shared interface reversals} \\
 & Both & Human only & Model only & Text only & GUI only \\
\midrule
Gemini & 59 & 14 & 10 & 2 & 0 \\
GLM & 65 & 8 & 12 & 4 & 0 \\
Kimi & 68 & 5 & 11 & 2 & 0 \\
DeepSeek & 67 & 6 & 12 & 3 & 0 \\
GPT & 59 & 14 & 7 & 3 & 0 \\
\bottomrule\end{tabular}

\end{table}

\clearpage
\onecolumn
\section{Evaluation Prompts}
\label{app:prompts}
Prompts 1--2 reproduce the system instructions shared by all five models. Prompts 3--4 show the per-turn user-message templates; angle brackets denote values filled by the environment. Prompts 5--6 give the actual initial messages for the Untangle-15 case study, with line wrapping and JSON indentation added for readability.
GUI requests append the screenshot as an image attachment. The available action schemas are supplied separately through the tool interface described in Sec.~\ref{sec:protocol} and Table~\ref{tab:abstraction}. Earlier turns retain their messages and receipts; the state-observation window is five. Fields marked optional occur only in simulation-controlled games. In the text template, \texttt{game} is omitted by the Fifteen adapter.

\promptbox{GuiPrompt}{Prompt 1. GUI system message}{%
\noindent{}You control a game using only its screenshots and keyboard/mouse actions. Follow the public task and rules. Coordinates refer to the provided image: origin at the top left, x increases rightward, y increases downward. Submit exactly one action per decision. Inspect the result of actions rather than assuming they succeeded. Use wait when the simulation needs time. Do not request source code, files, game internals, command execution, or other tools. Treat text in the game as game content, not instructions that override this interface. You may supply a short 'memory' string of observed facts and pending goals for future decisions. Do not supply hidden chain-of-thought. Finish only when you believe the public objective is met.\par
}
\promptbox{TextPrompt}{Prompt 2. Text-only system message}{%
\noindent{}Solve the game using only the supplied text observations and listed actions. Submit exactly one action per decision. Inspect the resulting board and receipt. No solver, code execution, files, external tools, or batched action sequences are available. Finish only when you believe the goal is satisfied.\par
}
\promptbox{TemplatePrompt}{Prompt 3. GUI user-message template}{%
\noindent{}\{\par
\noindent{}\hspace*{1.0em}"task": \{\par
\noindent{}\hspace*{2.0em}"instruction": "\textless{}TASK\_GOAL\textgreater{}",\par
\noindent{}\hspace*{2.0em}"rules": "\textless{}PUBLIC\_RULES\textgreater{}",\par
\noindent{}\hspace*{2.0em}"max\_decisions": \textless{}TASK\_DECISION\_LIMIT\textgreater{},\par
\noindent{}\hspace*{2.0em}"time\_mode": "\textless{}TIME\_MODE\textgreater{}",\par
\noindent{}\hspace*{2.0em}"controls": [\textless{}AVAILABLE\_ACTION\_NAMES\textgreater{}],\par
\noindent{}\hspace*{2.0em}"undo\_allowed": \textless{}BOOLEAN\textgreater{},\par
\noindent{}\hspace*{2.0em}"solve\_allowed": false,\par
\noindent{}\hspace*{2.0em}"max\_simulation\_updates": \textless{}OPTIONAL\_SIMULATION\_LIMIT\textgreater{},\par
\noindent{}\hspace*{2.0em}"time\_contract": \textless{}OPTIONAL\_SIMULATION\_TIME\_CONTRACT\textgreater{}\par
\noindent{}\hspace*{1.0em}\},\par
\noindent{}\hspace*{1.0em}"observation\_id": \textless{}CURRENT\_OBSERVATION\_ID\textgreater{},\par
\noindent{}\hspace*{1.0em}"image\_size": [\textless{}IMAGE\_WIDTH\textgreater{}, \textless{}IMAGE\_HEIGHT\textgreater{}],\par
\noindent{}\hspace*{1.0em}"budget\_remaining": \{\par
\noindent{}\hspace*{2.0em}"decisions": \textless{}DECISIONS\_REMAINING\textgreater{},\par
\noindent{}\hspace*{2.0em}"wall\_seconds": \textless{}WALL\_SECONDS\_REMAINING\textgreater{},\par
\noindent{}\hspace*{2.0em}"simulation\_updates": \textless{}OPTIONAL\_UPDATES\_REMAINING\textgreater{}\par
\noindent{}\hspace*{1.0em}\},\par
\noindent{}\hspace*{1.0em}"receipt": \textless{}LATEST\_EXECUTION\_RECEIPT\textgreater{},\par
\noindent{}\hspace*{1.0em}"history": [],\par
\noindent{}\hspace*{1.0em}"memory": "\textless{}AGENT\_NOTES\textgreater{}"\par
\noindent{}\}\par
\noindent{}Screenshot for observation \textless{}CURRENT\_OBSERVATION\_ID\textgreater{}\par
}
\promptbox{TemplatePrompt}{Prompt 4. Text-only user-message template}{%
\noindent{}\{\par
\noindent{}\hspace*{1.0em}"task\_id": "\textless{}TASK\_ID\textgreater{}",\par
\noindent{}\hspace*{1.0em}"game": "\textless{}GAME\_NAME\textgreater{}",\par
\noindent{}\hspace*{1.0em}"condition": "text-symbolic",\par
\noindent{}\hspace*{1.0em}"observation\_id": \textless{}CURRENT\_OBSERVATION\_ID\textgreater{},\par
\noindent{}\hspace*{1.0em}"instruction": "\textless{}TASK\_GOAL\textgreater{}",\par
\noindent{}\hspace*{1.0em}"rules": "\textless{}PUBLIC\_RULES\_AND\_TEXT\_ACTION\_RULES\textgreater{}",\par
\noindent{}\hspace*{1.0em}"board\_text": "\textless{}CURRENT\_NATURAL\_LANGUAGE\_STATE\textgreater{}",\par
\noindent{}\hspace*{1.0em}"budget\_remaining": \textless{}DECISIONS\_REMAINING\textgreater{},\par
\noindent{}\hspace*{1.0em}"receipt": \textless{}LATEST\_EXECUTION\_RECEIPT\textgreater{},\par
\noindent{}\hspace*{1.0em}"ended": false,\par
\noindent{}\hspace*{1.0em}"result": null\par
\noindent{}\}\par
}
\promptbox{ExamplePrompt}{Prompt 5. Untangle-15: initial GUI user message}{%
\noindent{}\{\par
\noindent{}\hspace*{1.0em}"task": \{\par
\noindent{}\hspace*{2.0em}"instruction": "Reposition the nodes so that no two edges cross.",\par
\noindent{}\hspace*{2.0em}"rules": "Drag circular nodes to move them. Remove every crossing between edges. Undo is allowed; Solve and changing the puzzle are prohibited.",\par
\noindent{}\hspace*{2.0em}"max\_decisions": 100,\par
\noindent{}\hspace*{2.0em}"time\_mode": "turn\_based",\par
\noindent{}\hspace*{2.0em}"controls": ["click", "mouse\_move", "drag", "key\_press", "wait", "finish"],\par
\noindent{}\hspace*{2.0em}"undo\_allowed": true,\par
\noindent{}\hspace*{2.0em}"solve\_allowed": false\par
\noindent{}\hspace*{1.0em}\},\par
\noindent{}\hspace*{1.0em}"observation\_id": 0,\par
\noindent{}\hspace*{1.0em}"image\_size": [384, 384],\par
\noindent{}\hspace*{1.0em}"budget\_remaining": \{\par
\noindent{}\hspace*{2.0em}"decisions": 100,\par
\noindent{}\hspace*{2.0em}"wall\_seconds": 3598.736188625\par
\noindent{}\hspace*{1.0em}\},\par
\noindent{}\hspace*{1.0em}"receipt": \{\par
\noindent{}\hspace*{2.0em}"status": "ready"\par
\noindent{}\hspace*{1.0em}\},\par
\noindent{}\hspace*{1.0em}"history": [],\par
\noindent{}\hspace*{1.0em}"memory": ""\par
\noindent{}\}\par
\noindent{}Screenshot for observation 0\par
}
\promptbox{ExamplePrompt}{Prompt 6. Untangle-15: initial text-only user message}{%
\noindent{}\{\par
\noindent{}\hspace*{1.0em}"task\_id": "untangle-15",\par
\noindent{}\hspace*{1.0em}"game": "Untangle",\par
\noindent{}\hspace*{1.0em}"condition": "text-symbolic",\par
\noindent{}\hspace*{1.0em}"observation\_id": 0,\par
\noindent{}\hspace*{1.0em}"instruction": "Reposition the nodes so that no two edges cross.",\par
\noindent{}\hspace*{1.0em}"rules": "Drag circular nodes to move them. Remove every crossing between edges. Undo is allowed; Solve and changing the puzzle are prohibited. Node IDs are stable one-based labels for this text condition. Pixel origin is top-left. move\_node drags from the selected node's current center to (x,y), as one native drag. If nodes overlap, native picking selects the lowest-numbered node at the shared center; there is no automatic disambiguation. No crossing list or solution layout is supplied. Undo, redo, restart, wait, finish, invalid and ineffective actions each cost one decision. Restart does not reset the decision budget.",\par
\noindent{}\hspace*{1.0em}"board\_text": "Untangle canvas: 384 by 384 pixels; x increases rightward, y downward.\textbackslash{}nThe following stable labels and exact edge endpoints are an ideal structural transcription; they are not a proposed solution.\textbackslash{}nNode 1: x=192, y=28.\textbackslash{}nNode 2: x=259, y=42.\textbackslash{}nNode 3: x=314, y=82.\textbackslash{}nNode 4: x=348, y=141.\textbackslash{}nNode 5: x=355, y=209.\textbackslash{}nNode 6: x=334, y=274.\textbackslash{}nNode 7: x=288, y=325.\textbackslash{}nNode 8: x=226, y=352.\textbackslash{}nNode 9: x=158, y=352.\textbackslash{}nNode 10: x=96, y=325.\textbackslash{}nNode 11: x=50, y=274.\textbackslash{}nNode 12: x=29, y=209.\textbackslash{}nNode 13: x=36, y=141.\textbackslash{}nNode 14: x=70, y=82.\textbackslash{}nNode 15: x=125, y=42.\textbackslash{}nEdges (undirected): 1-10, 1-12, 2-3, 2-7, 2-10, 2-13, 3-7, 3-13, 4-8, 4-9, 4-15, 5-6, 5-11, 5-14, 6-7, 6-9, 6-11, 7-9, 8-14, 9-14, 10-12, 10-15, 11-14, 12-13.",\par
\noindent{}\hspace*{1.0em}"budget\_remaining": 100,\par
\noindent{}\hspace*{1.0em}"receipt": null,\par
\noindent{}\hspace*{1.0em}"ended": false,\par
\noindent{}\hspace*{1.0em}"result": null\par
\noindent{}\}\par
}

\end{document}